\documentclass[10pt,twocolumn,letterpaper]{article}

\usepackage[pagenumbers]{cvpr}

\usepackage{cuted}
\usepackage{caption}
\usepackage{booktabs}
\usepackage{multirow}
\usepackage{array}
\usepackage{makecell}
\newcolumntype{L}[1]{>{\raggedright\arraybackslash}p{#1}}
\usepackage{amsmath,amssymb,bm}
\usepackage{siunitx}
\usepackage{xspace}
\usepackage{graphicx}
\usepackage{pifont}
\usepackage[ruled,vlined,linesnumbered]{algorithm2e}
\usepackage{tikz}
\usetikzlibrary{positioning,arrows.meta,calc,fit,backgrounds,shapes.geometric,decorations.pathreplacing,patterns}

\newcommand{\ci}[2]{{\tiny$[#1,#2]$}}

\newcommand{\best}[1]{\textbf{#1}}
\newcommand{\second}[1]{\underline{#1}}

\newcommand{\wff}{Wavefront Forcing\xspace}
\newcommand{\papername}{SceneRoll\xspace}
\newcommand{\ggpt}{GaussianGPT\xspace}
\newcommand{\wg}{WorldGrow\xspace}
\newcommand{\rf}{Rolling Forcing\xspace}
\newcommand{\kid}{KID$\times10^3$\xspace}

\renewcommand{\paragraph}[1]{\vspace{.3em}\noindent\textbf{#1.}}

\providecommand{\tok}{\mathbf{u}}
\providecommand{\lv}{\ell}
\providecommand{\lvmap}{\boldsymbol{\ell}}
\providecommand{\den}{f_\theta}
\providecommand{\win}{W}
\providecommand{\grp}{G}

\providecommand{\x}{\mathbf{x}}

\providecommand{\xhat}{\hat{\mathbf{x}}^{0}}
\providecommand{\ephat}{\hat{\boldsymbol{\epsilon}}}

\providecommand{\wfd}{WorldFlow3D\xspace}

\newcommand{\fitto}[2]{\sbox0{#2}\ifdim\wd0>#1\relax\resizebox{#1}{!}{\usebox0}\else\usebox0\fi}
\newcommand{\stk}[2]{\begin{tabular}[c]{@{}c@{}}#1\\#2\end{tabular}}

\definecolor{cvprblue}{rgb}{0.21,0.49,0.74}
\usepackage[pagebackref,breaklinks,colorlinks,allcolors=cvprblue]{hyperref}

\title{SceneRoll: Stable Unbounded 3D Gaussian Scene Generation with \newline Diffusion Forcing}

\author{
    Leo Keber \qquad Matthias Nie{\ss}ner \qquad Yu Chi\\
    Technical University of Munich\\
    {\small\url{https://leokeber.github.io/projects/SceneRoll/}}
}

\begin{document}
\twocolumn[{%
\renewcommand\twocolumn[1][]{#1}%
\maketitle
\vspace{-2.2em}
\begin{center}
  \includegraphics[width=\textwidth]{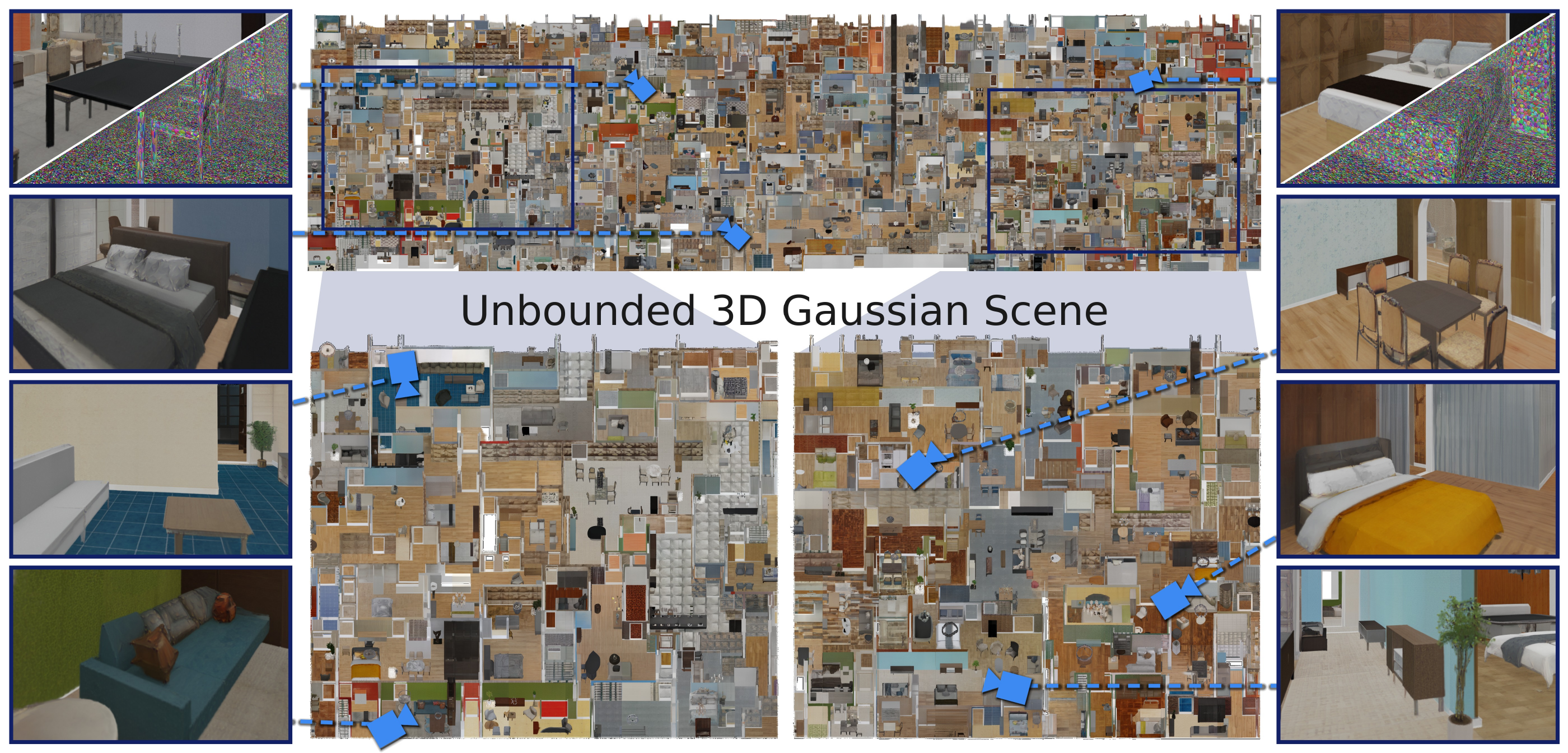}
  \vspace{-1.4em}
  \captionof{figure}{We introduce \textbf{SceneRoll}, a diffusion approach for generating unbounded 3D Gaussian scenes. We train SceneRoll on a dense canvas of structured latents, encoding geometry and appearance jointly, and synthesize unbounded scenes window by window with a wavefront sampler that keeps overlapping regions revisable until their last window.}
  \label{fig:teaser}
\end{center}
\vspace{0.4em}
}]

\begin{abstract}

We propose SceneRoll, a Diffusion Forcing model for unbounded indoor 3D Gaussian scene generation. Existing methods for large-scale 3D scene generation generate scenes by conditioning each new window on previously generated content that remains fixed. Errors in earlier windows therefore cannot be corrected and propagate to later ones. To generate scenes of arbitrary size, we apply Diffusion Forcing to a dense latent canvas of 3D scenes, assigning an individual noise level to every token. This allows overlapping regions to remain partially noisy, such that existing content can still be refined while new windows are generated. To this end, we introduce a wavefront sampler that traverses the scene at a constant cost per window, together with Wavefront Forcing, a training scheme that matches the noise levels seen during training to those of the sampler. As a result, a single model supports unconditional generation, scene completion, and scene extension. Through extensive experiments, we demonstrate that SceneRoll significantly improves visual quality over prior work, with substantially reduced drift over the evaluated distances from the initial window.

\end{abstract}

\section{Introduction}
There is an increasing demand for large 3D environments in applications such as video games, virtual reality, and embodied AI. 3D Gaussian Splatting~\cite{kerbl2023gaussians} has become a popular representation for such environments. Recent generative models have shown impressive results in synthesizing 3D Gaussian scenes~\cite{roessle2024l3dg,gaussiangpt2026,li2026worldgrow}. However, these models operate on volumes of a fixed size, and larger scenes are obtained by applying them to overlapping windows.

Generating unbounded scenes in this way remains challenging, as the quality of the first window has to be maintained at any distance from it. Existing methods typically generate one window at a time, conditioned on the previously generated ones, either by outpainting~\cite{wu2024blockfusion,meng2025lt3sd,li2026worldgrow} or by autoregressive token prediction~\cite{gaussiangpt2026}. While these methods can extend scenes indefinitely, they keep previously generated content fixed. This content cannot adapt to later windows, and its errors propagate to them. In practice, the quality of autoregressively generated scenes degrades with the distance from the first window~\cite{gaussiangpt2026}, and the appearance of outpainted scenes increasingly deviates from that of their first window (\cref{fig:stability}). Alternatively, all windows can be denoised jointly~\cite{bartal2023multidiffusion,joshi2026worldflow3d}, such that overlapping windows remain consistent. However, the extent of the scene must then be fixed in advance, and every denoising step processes the entire scene.

\begin{figure*}[t]
  \centering
  \includegraphics[width=\textwidth]{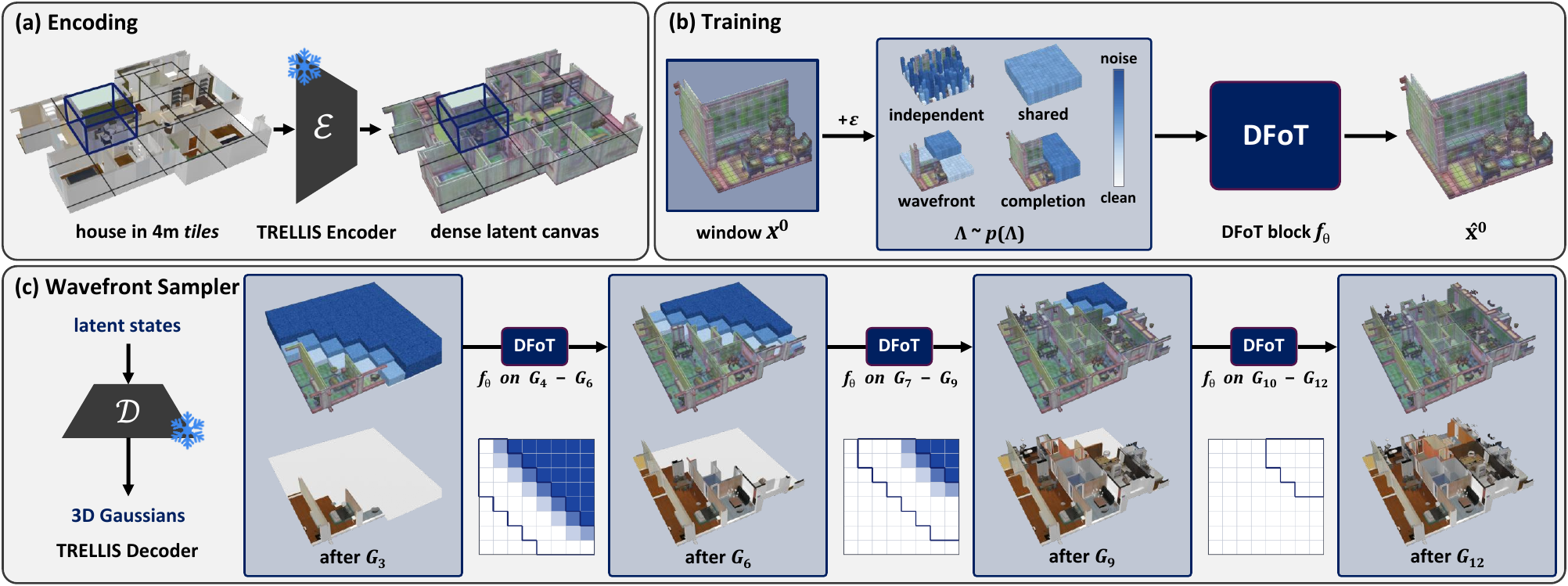}
  \vspace{-1.6em}
  \caption{\textbf{Overview of SceneRoll.} (a)~The frozen TRELLIS encoder~$\mathcal{E}$ maps each $4$\,m tile to a dense canvas of structured latents and occupancy. (b)~A Diffusion Forcing transformer~$f_\theta$ denoises a window~$\mathbf{x}^0$ noised with a per-token noise-level map $\Lambda \sim p(\Lambda)$, a mixture of independent, shared, wavefront, and completion maps. The map alone selects generation, completion, or extension. (c)~Our wavefront sampler applies~$f_\theta$ to half-overlapping windows, one anti-diagonal~$G_d$ at a time, and keeps each overlap partially noisy until all windows that cover it are denoised (top: latents after $G_3$, $G_6$, $G_9$, $G_{12}$; bottom: 3D Gaussians from the TRELLIS decoder~$\mathcal{D}$). The maps between the steps show the window lattice from above: each cell is colored by its noise level after the step (white: clean, blue: pure noise), and the outline marks the cells covered by the windows of that step.}
  \label{fig:overview}
  \vspace{-0.5em}
\end{figure*}

To address these challenges, we propose SceneRoll, a novel diffusion model for the generation of unbounded 3D Gaussian scenes (\cref{fig:teaser}). Key to our approach is keeping each overlap between neighboring windows partially noisy until all windows that cover it have been denoised, such that its content can still be revised as the scene grows. To this end, we build on Diffusion Forcing~\cite{chen2024diffusionforcing}, which assigns each video frame its own noise level. We represent a scene as a dense voxel grid that stores TRELLIS latents~\cite{xiang2024trellis} and an occupancy value in every voxel, and we assign a separate noise level to each token, \ie, to each $4^3$ block of voxels (\cref{fig:overview}). In contrast to two-stage pipelines~\cite{xiang2024trellis,li2026worldgrow}, which fix the
geometry before generating the appearance, this grid allows us to denoise geometry and appearance jointly, so that both can still be revised in the overlaps. Since known content enters at noise level zero, the same model also performs scene completion.

We further introduce a wavefront sampler that, similar to rolling diffusion samplers for video~\cite{ruhe2024rolling,sun2025ardiffusion,rollingforcing2025}, keeps windows farther from the first window noisier and processes them in diagonal wavefronts. No window is thus conditioned on completed content, and every window after the first has the same cost. The resulting noise-level maps, which rise from the corner closest to the first window to the opposite corner, rarely occur when levels are sampled independently per token as in standard Diffusion Forcing. We therefore propose Wavefront Forcing, which adds them to the training of the denoiser.

On 3D-FRONT~\cite{fu2021front}, SceneRoll significantly outperforms existing methods, and in scene extension it achieves a lower KID at every distance from the first window with substantially reduced drift. On real ScanNet++ scans~\cite{yeshwanth2023scannetpp}, unseen by all methods during training, it completes the withheld part with the lowest LPIPS (\cref{tab:completion}). In summary, our contributions are:
\begin{itemize}
  \setlength{\itemsep}{1pt}\setlength{\parskip}{0pt}
  \item We introduce a diffusion model for 3D Gaussian scenes with per-token noise levels on a dense grid of structured 3D latents and occupancy, which
  denoises geometry and appearance jointly and performs both generation and completion with a single model (\cref{sec:sdf}).
  \item We propose a wavefront sampler that keeps overlaps between windows partially noisy until all windows that cover them have been
  denoised, together with \wff, which trains the denoiser on the noise levels of this sampler. As a result, previously generated content
  can still be revised while the scene is extended, at a constant cost per window (\cref{sec:sampler,sec:wff}).
\end{itemize}
\section{Related Work}

\paragraph{3D Scene Generation}
Indoor scenes are commonly synthesized by retrieving furniture and predicting its layout with autoregressive~\cite{wang2021sceneformer,paschalidou2021atiss}, diffusion~\cite{tang2024diffuscene,lin2024instructscene,yang2024physcene,hu2026midiffusion}, or language models~\cite{feng2023layoutgpt,yang2024holodeck}, or by procedural rules~\cite{raistrick2023infinigen,raistrick2024infinigenindoors}. Many recent methods lift pretrained image or video diffusion models to 3D~\cite{hoellein2023text2room,fridman2023scenescape,zhang2024text2nerf,chung2025luciddreamer,schult2024controlroom3d,zhou2024dreamscene360,gao2024cat3d,liang2025wonderland,fang2026spatialgen,schneider2025worldexplorer} or grow a scene along a camera path~\cite{liu2021infinitenature,yu2024wonderjourney,yu2025wonderworld}, with a scene prior learned from 2D data. Methods that learn from 3D scenes use radiance fields~\cite{bautista2022gaudi,kim2023nfldm}, latent triplanes~\cite{wu2024blockfusion}, latent trees~\cite{meng2025lt3sd}, or voxel grids~\cite{ju2024diffindscene,ren2024xcube,bokhovkin2024scenefactor}. Related tasks are scan completion~\cite{dai2018scancomplete,dai2021spsg,seen2scene2026} and the outdoor generation of semantic occupancy~\cite{lee2024semcity,liu2024pdd,bian2025dynamiccity}, cities and landscapes~\cite{lin2023infinicity,chen2023scenedreamer,xie2024citydreamer}, or driving scenes~\cite{lu2025infinicube,yang2025xscene,zhang2024hgca}.
Generative models for 3D Gaussians mostly handle single objects~\cite{zhang2024gaussiancube,tang2024lgm,lin2025diffsplat} or bounded scenes~\cite{yang2025prometheus,szymanowicz2025bolt3d,gao2025can3tok}. L3DG~\cite{roessle2024l3dg} and GaussianGPT~\cite{gaussiangpt2026} use latent diffusion and autoregressive prediction of quantized tokens, respectively. TRELLIS~\cite{xiang2024trellis} represents objects by structured latents, \ie, sparse voxels with local features that decode to 3D Gaussians. We build on these latents but, similar to L3DG, store occupancy and features in one dense voxel grid, so that geometry and appearance are denoised jointly.
Several methods extend a scene window by window~\cite{wu2024blockfusion,lee2025nuiscene,engstler2025syncity}. WorldGrow~\cite{li2026worldgrow} inpaints the structured latents of each new block from its generated neighbors, and GaussianGPT continues a sequence of Gaussian tokens within a sliding context window. In both, generated content remains fixed. Other methods fuse overlapping windows that are denoised at the same time, as MultiDiffusion~\cite{bartal2023multidiffusion} does for images: LT3SD for the finer levels of its latent tree, and WorldFlow3D~\cite{joshi2026worldflow3d} and TRELLISWorld~\cite{chen2025trellisworld} for all chunks of a scene, whose extent must then be fixed in advance. We average predictions only within one anti-diagonal. Later windows start from partially denoised overlaps, so tokens remain revisable until their last window.

\paragraph{Diffusion Forcing and Rolling Video Diffusion} Diffusion Forcing~\cite{chen2024diffusionforcing} gives every frame its own noise level, and History-Guided Video Diffusion~\cite{song2025hgvd} extends it to a variable number of past frames. Rolling diffusion models denoise windows whose noise levels increase toward the newest frame and train on this schedule~\cite{ruhe2024rolling,sun2025ardiffusion,chen2025skyreelsv2}, FIFO-Diffusion~\cite{kim2024fifo} applies it to a pretrained model without training, and \rf~\cite{rollingforcing2025} trains on self-generated histories with an attention sink, following~\cite{yin2025causvid,huang2025selfforcing}. On images, region-wise noise levels serve inpainting~\cite{kim2025rad}, difficulty-aware sampling~\cite{schusterbauer2026patchforcing}, and flexible generation orders~\cite{wewer2025srm,asyncpatch2026}. Closest to our approach are AsyncPatch Diffusion~\cite{asyncpatch2026}, which trains on spatially structured noise levels, and Diffusion ReRoll~\cite{kim2026reroll}, which keeps denoised predictions revisable in robotic sequence prediction. Both operate on sequences or canvases of fixed extent, whereas we roll an overlapping 2D wavefront over an unbounded lattice of 3D windows that share tokens, and train on its noise levels with \wff.

\section{Method}
\label{sec:method}

Our goal is to generate 3D Gaussian scenes of arbitrary extent with a single diffusion model that operates on fixed-size windows. To this end, we build on Diffusion Forcing (\cref{sec:prelim}) and encode scenes into a dense canvas of structured latents, on which we train a denoiser with one noise level per token (\cref{sec:sdf}). Given
this denoiser, a wavefront sampler rolls the scene out over a lattice of overlapping windows and determines the noise level of every token from the lattice alone (\cref{sec:sampler}). Wavefront Forcing adds these noise levels to the training of the denoiser (\cref{sec:wff}). An overview of our approach is shown in \cref{fig:overview}.

\subsection{Preliminaries}
\label{sec:prelim}

\paragraph{Diffusion Forcing}
Diffusion Forcing (DF)~\cite{chen2024diffusionforcing} assigns each token $\mathbf{u}$ of a set its own noise level $\ell_{\mathbf{u}}\in[0,1]$, where $\ell=0$ denotes clean data and $\ell=1$ pure Gaussian noise. A clean token $\mathbf{x}^0_{\mathbf{u}}$ is noised as
\begin{equation}
  \mathbf{x}_{\mathbf{u}}=\sqrt{\bar{\alpha}(\ell_{\mathbf{u}})}\,\mathbf{x}^0_{\mathbf{u}}+\sqrt{1-\bar{\alpha}(\ell_{\mathbf{u}})}\,\boldsymbol\epsilon_{\mathbf{u}},
  \qquad \boldsymbol\epsilon_{\mathbf{u}}\sim\mathcal{N}(\mathbf{0},\mathbf{I}),
  \label{eq:forward}
\end{equation}

where $\bar{\alpha}$ follows a cosine schedule~\cite{nichol2021improved}. The level acts as a mask. A token at $\ell=0$ is fully visible to the denoiser, a token at $\ell=1$ carries no information, and intermediate levels pass partial information~\cite{chen2024diffusionforcing,song2025hgvd}. A denoiser trained with independent levels can thus condition on any subset of tokens, clean or partially noised. We call tokens that are given as clean context \emph{fixed}. They stay at $\ell=0$ and are never updated. At test time, a DF sampler is defined by a schedule that prescribes the level of every token at every denoising step, such as DF's scheduling matrix over a sequence~\cite{chen2024diffusionforcing} or DFoT's sliding window over video frames~\cite{song2025hgvd}. Our sampler is such a schedule over a 2D lattice of windows.

\paragraph{Structured Latents}
TRELLIS~\cite{xiang2024trellis} represents a shape in a voxel grid by latents on its $M$ occupied surface voxels, $\mathbf{z}=\{(\mathbf{p}_i,\mathbf{z}_i)\}_{i=1}^{M}$, where $\mathbf{p}_i$ is the voxel position and $\mathbf{z}_i$ a low-dimensional latent. A frozen encoder $\mathcal{E}$ averages DINOv2~\cite{oquab2023dinov2} features of multi-view renders onto these voxels, and a frozen decoder $\mathcal{D}$ maps the latents to 3D Gaussians. Following \wg~\cite{li2026worldgrow}, we cover each house with a regular grid of $4$\,m \emph{tiles}, each clipped from the house mesh, scaled into the unit cube, and encoded with the unchanged TRELLIS encoder.

\subsection{Diffusion Forcing on a Dense Canvas}
\label{sec:sdf}

\paragraph{Dense Latent Canvas}
TRELLIS and \wg generate these structured latents in two stages, first the sparse occupancy and then the features of the occupied voxels. This decoupling prevents later windows from revising the geometry of earlier ones. We therefore represent a scene as a dense \emph{canvas}, in which every voxel stores the latent channels, set to zero if the voxel is empty, together with an occupancy channel that is $+1$ for occupied and $-1$ for empty voxels. Geometry and appearance are thus denoised jointly and remain revisable until a voxel is completed. A \emph{window} is a crop of the canvas with the extent of one tile, and neighboring windows are offset by half a tile (\cref{sec:sampler}). To keep full attention tractable, we pack small cubic blocks of voxels into tokens (see supplement).

\paragraph{Per-Token Noise Levels}
Whereas video Diffusion Forcing~\cite{chen2024diffusionforcing,song2025hgvd} gives each frame its own level, we give one to each block of voxels, since completion and extension operate on arbitrary parts of a window. The noise-level map then defines the task. A constant map generates a window from scratch, a map that is zero on the known tokens completes it, and the maps of \cref{sec:sampler} extend a scene.

\paragraph{Denoiser}
The denoiser $\den$ is a DiT~\cite{peebles2023dit} with full attention and 3D rotary position embeddings~\cite{su2021rope} over the tokens of a window. It receives the noise levels of the voxels as additional input channels, is conditioned on each token's level
through adaptive layer normalization, and receives a self-conditioning estimate $\mathbf h$ of the clean canvas~\cite{chen2023analogbits}. Since windows are offset by half a tile while the TRELLIS decoder expects tile-aligned inputs, we decode tiles rather than windows. To inform the denoiser where tile boundaries lie within its window, we additionally provide each token's position within its tile, which we call the tile phase $\boldsymbol\phi$. For a training example with noise-level map $\lvmap$, let $\mathcal U$ be the tokens with $\lv_\tok>0$, and let $\mathbf v_\tok=\sqrt{\bar{\alpha}(\lv_\tok)}\,\boldsymbol\epsilon_\tok-\sqrt{1-\bar{\alpha}(\lv_\tok)}\,\mathbf x^0_\tok$ be the velocity target~\cite{salimans2022progressive} of the noised token $\x_\tok$ of \cref{eq:forward}. We minimize
\begin{equation}
  \mathcal L=\mathbb E\Big[\tfrac{1}{|\mathcal U|}\textstyle\sum_{\tok\in\mathcal U}\big\|\den(\x,\lvmap,\boldsymbol\phi,\mathbf h)_\tok-\mathbf v_\tok\big\|_2^2\Big]
  \label{eq:loss}
\end{equation}
over all channels, including the zero latents of empty voxels, so that a single loss supervises both geometry and appearance.

\subsection{Wavefront Sampler}
\label{sec:sampler}

\paragraph{Window Order} At inference time, our wavefront sampler generates a scene with the same denoiser over a lattice of windows $\win_{ij}$ that overlap by half a window (\cref{fig:overview}c). We divide the floor plan into \emph{cells} of half a window. Each window then consists of four cells, and every interior cell is covered by four windows. A window can be processed once its left and lower neighbors have been processed, and all windows with the same $i+j$ reach this point at the same time. We therefore traverse the lattice one \emph{anti-diagonal} $\grp_d=\{\win_{ij}:i+j=d\}$ at a time, where $d$ is the lattice distance from the first window. Windows of the
same anti-diagonal are independent and form one batch.

\paragraph{Handoff Rule} Every cell starts at level $1$ and is denoised monotonically. The handoff rule sets the level at which an anti-diagonal passes a cell on to the following anti-diagonals. The four windows that cover an interior cell belong to three successive anti-diagonals, and we let each of them remove the same share of noise. Concretely, let $N_c$ be the number of anti-diagonals whose windows cover cell $c$. After the $n$-th of them, the cell is left at level
\begin{equation}
  \lv^{\mathrm{stop}}_c(n)=1-\frac{n}{N_c}.
  \label{eq:coverage}
\end{equation}

We compute $N_c$ from the lattice of the requested scene before sampling, so it also counts the anti-diagonals that have not been reached yet. A cell at the unfinished frontier is thus left at a level $1-n/N_c>0$ until its remaining anti-diagonals have been processed, and only cells on the outer boundary of the lattice, which fewer anti-diagonals cover ($N_c=2$ along an edge, $N_c=1$ at a corner), are completed earlier. Thus, no cell is completed before its last window, and later windows can revise earlier content.

\paragraph{Denoising an Anti-Diagonal} Within $\grp_d$, we interpolate the level of each token linearly from its level $\lv^{\mathrm{start}}_\tok$ at the beginning of $\grp_d$ to its stop level, as the progress $\tau$ goes from $0$ to $1$:
\begin{equation}
  \lv_\tok(\tau)=(1-\tau)\,\lv^{\mathrm{start}}_\tok+\tau\,\lv^{\mathrm{stop}}_\tok.
  \label{eq:coupled}
\end{equation}
At each step, every window first evaluates $\den$ on its crop of the scene. Adjacent windows of the same anti-diagonal share one cell, and we average their clean estimates on this cell, similar to MultiDiffusion~\cite{bartal2023multidiffusion}:
\begin{equation}
  \xhat_\tok=\frac{1}{|\mathcal W_d(\tok)|}\sum_{\win\in\mathcal W_d(\tok)}\hat{\mathbf x}^{0,\win}_\tok,
  \label{eq:avg}
\end{equation}
where $\mathcal W_d(\tok)$ denotes the windows of $\grp_d$ that contain $\tok$. The noise estimates $\ephat_\tok$ are averaged in the same way. Finally, a stochastic DDIM step~\cite{song2021ddim} updates every token, and the averaged estimate is the self-conditioning input $\mathbf h$ of all windows in the next step. The first window has no context and is sampled with the full number of denoising steps, as in unconditional generation. To keep the cost per window independent of the scene size, every later anti-diagonal uses a fixed, smaller number of steps. The TRELLIS decoder then converts each $4$\,m tile into 3D Gaussians.

\subsection{Wavefront Forcing}
\label{sec:wff}

The noise-level maps of the sampler, which we call \emph{wavefront maps}, depend only on the lattice and not on the content. Within a window, they are constant on each of the four cells and rise from the lower-left to the upper-right cell (\cref{fig:overview}c). Standard Diffusion Forcing, however, samples the level of each token independently, and independent levels for all tokens of a window almost never form four constant blocks. The denoiser sees the maps of its own sampler only at test time. Following rolling video models, which avoid this mismatch by training on the ramp they use at inference~\cite{ruhe2024rolling,sun2025ardiffusion,rollingforcing2025}, Wavefront Forcing adds the wavefront maps to the training mixture. Concretely, we enumerate the wavefront maps once, without running the network. The map of a window is determined by its start and stop levels and by the progress $\tau$, and the sampler visits only a small set of start-stop pairs. During training, we draw a pair with the frequency at which the sampler visits it, draw $\tau$ uniformly, and randomly mirror the map along the lattice axes. We mix these maps with those of the other tasks and draw each training map from a mixture
\begin{equation}
  p(\lvmap)=w_{\mathrm{ind}}\,p_{\mathrm{ind}}+w_{\mathrm{sh}}\,p_{\mathrm{sh}}+w_{\mathrm{wave}}\,p_{\mathrm{wave}}+w_{\mathrm{comp}}\,p_{\mathrm{comp}},
  \label{eq:mix}
\end{equation}
where $p_{\mathrm{ind}}$ draws independent levels per token, $p_{\mathrm{sh}}$ one shared level for the whole window, $p_{\mathrm{wave}}$ a wavefront map, and $p_{\mathrm{comp}}$ a completion map, which is zero on a set of known tokens (a slab, box, half, quarter, or L-shape) and takes one shared level elsewhere. Since we found that a larger weight of wavefront maps degrades the quality of single windows, we assign half of the mixture weight to independent and shared levels.

\newlength{\qcw}\setlength{\qcw}{0.118\textwidth}
\newcommand{\qcell}[5]{%
  \begin{tikzpicture}[x=\qcw/768, y=-\qcw/768, baseline=(current bounding box.center)]
    \node[anchor=north west, inner sep=0] at (0,0) {\includegraphics[width=\qcw]{#1_ov}};
    \draw[blue!70!black, line width=1.0pt] (#2,#3) rectangle (#4,#5); \draw[white, line width=0.8pt] ($(#2,#3)+(12.5,12.5)$) rectangle ($(#4,#5)+(-12.5,-12.5)$);
    \node[anchor=north west, inner sep=0] at (776,0) {\includegraphics[width=\qcw]{#1_cu}};
    \draw[blue!70!black, line width=0.8pt] (776,0) rectangle (1544,768);
  \end{tikzpicture}}
\newcommand{\qlab}[1]{\raisebox{-0.5\height}{\rotatebox{90}{\scriptsize #1}}}%
\begin{figure*}[t]
  \centering
  \setlength{\tabcolsep}{1pt}\renewcommand{\arraystretch}{0.4}%
  \begin{tabular}{@{}c@{\hspace{2pt}}c@{\hspace{3pt}}c@{\hspace{3pt}}c@{\hspace{3pt}}c@{}}
    & \scriptsize Floor & \scriptsize Bed & \scriptsize Storage & \scriptsize Chairs\\[2pt]
    \qlab{\wfd~\cite{joshi2026worldflow3d}} & \qcell{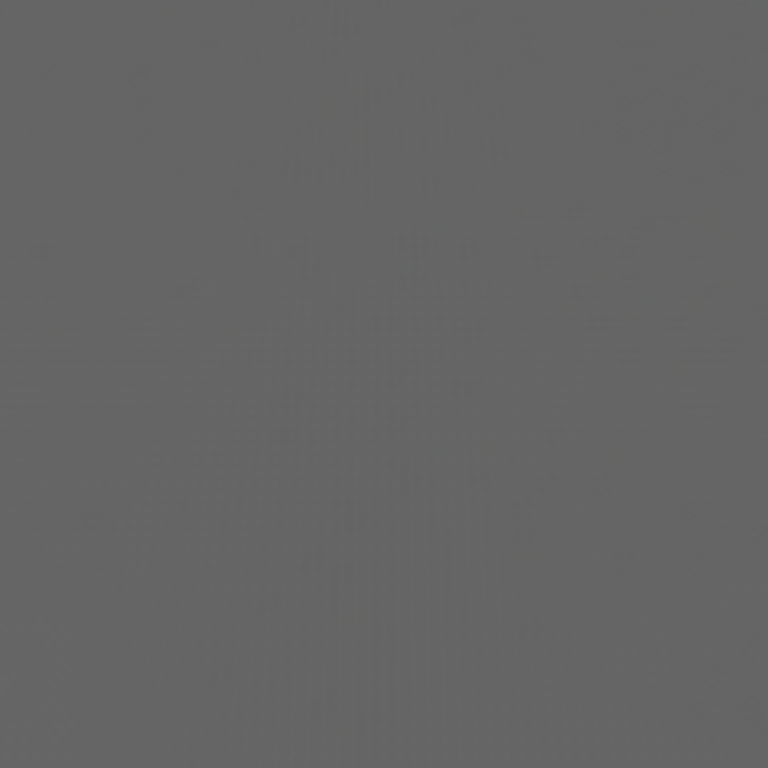}{443}{204}{619}{389} & \qcell{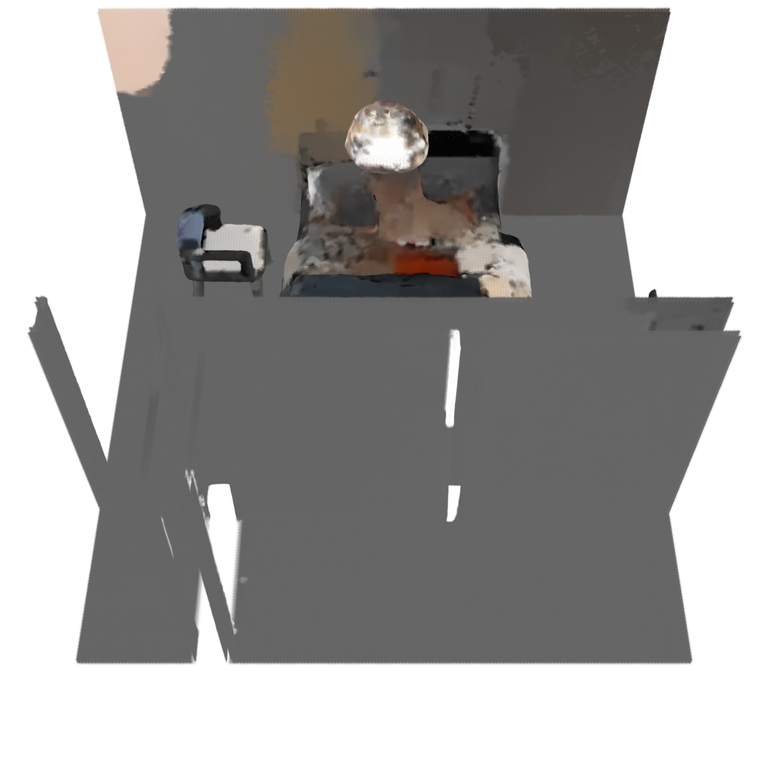}{277}{98}{504}{358} &
      \qcell{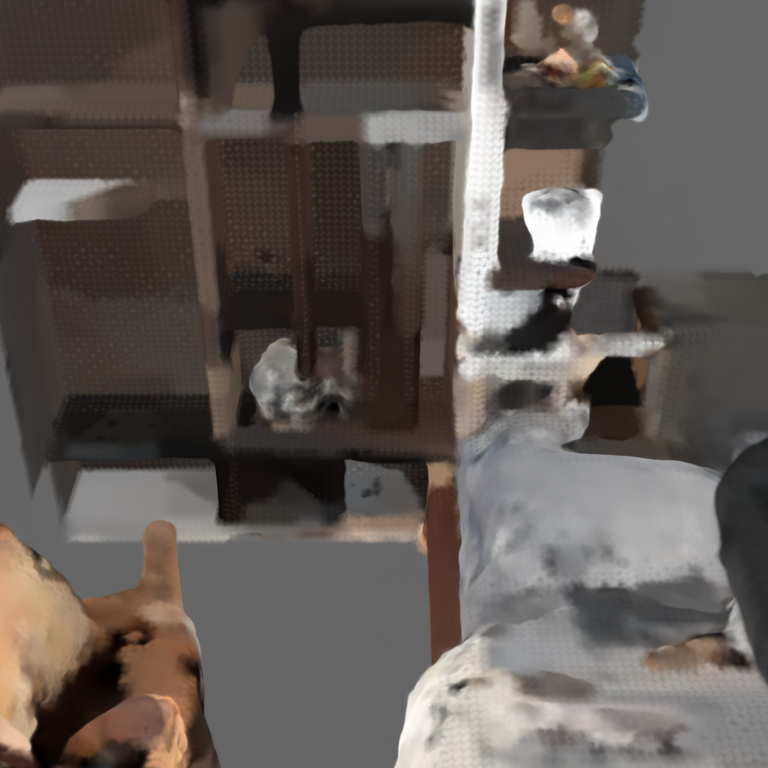}{215}{50}{491}{389} & \qcell{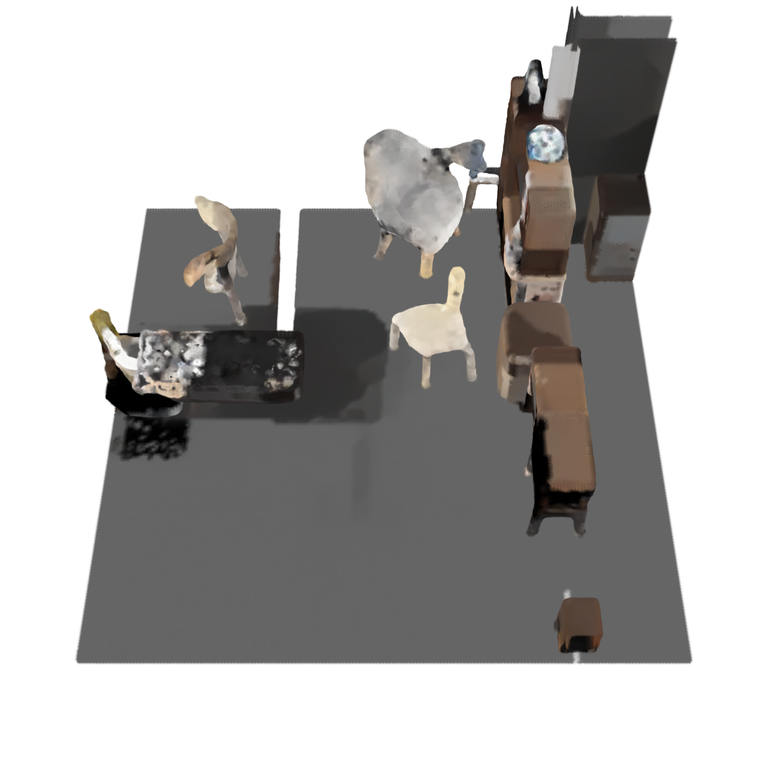}{310}{152}{546}{421}\\[2pt]
    \qlab{\ggpt~\cite{gaussiangpt2026}} & \qcell{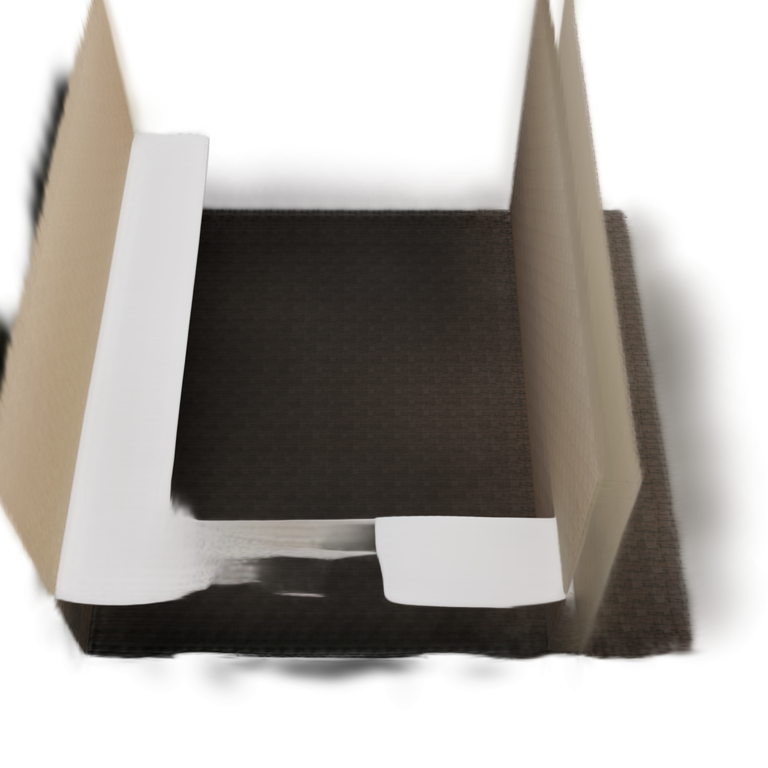}{296}{273}{471}{466} & \qcell{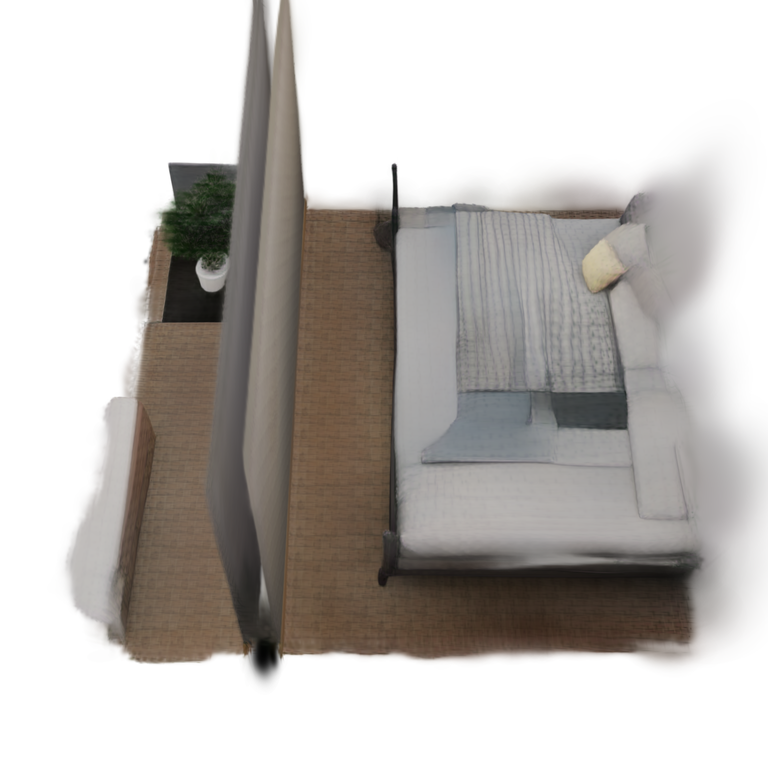}{371}{197}{695}{540} &
      \qcell{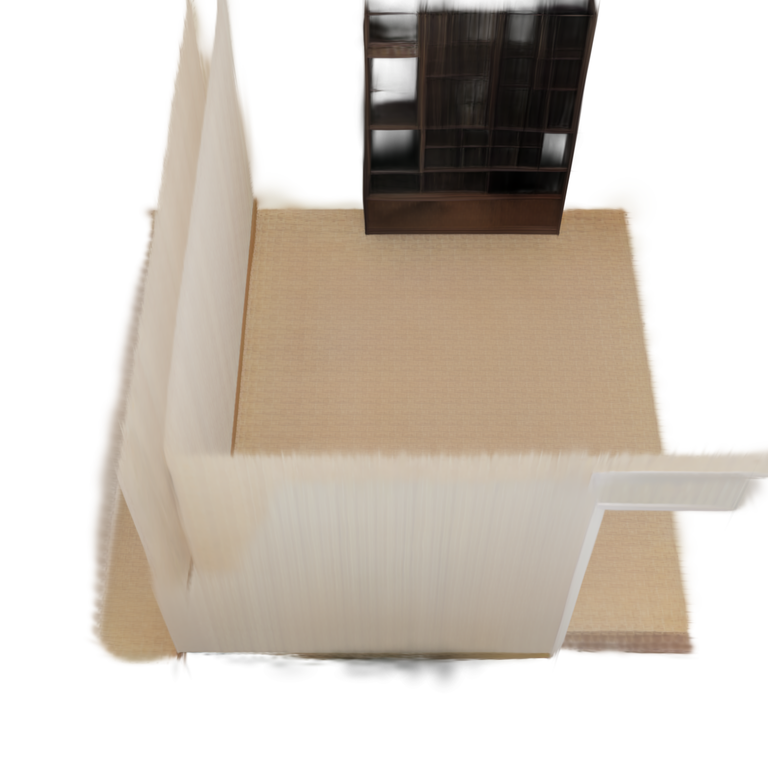}{339}{0}{608}{330} & \qcell{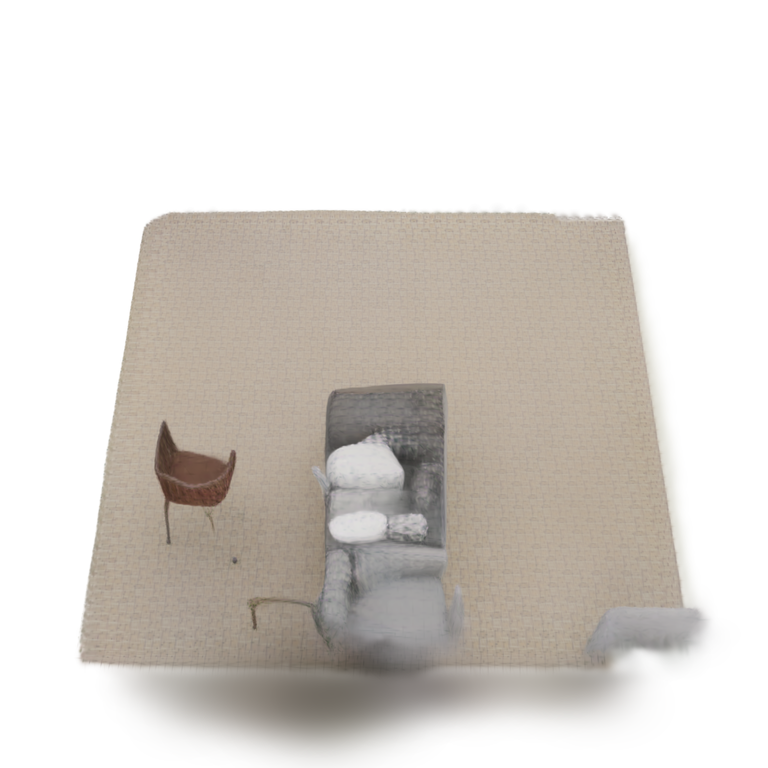}{69}{371}{350}{666}\\[2pt]
    \qlab{\wg~\cite{li2026worldgrow}} & \qcell{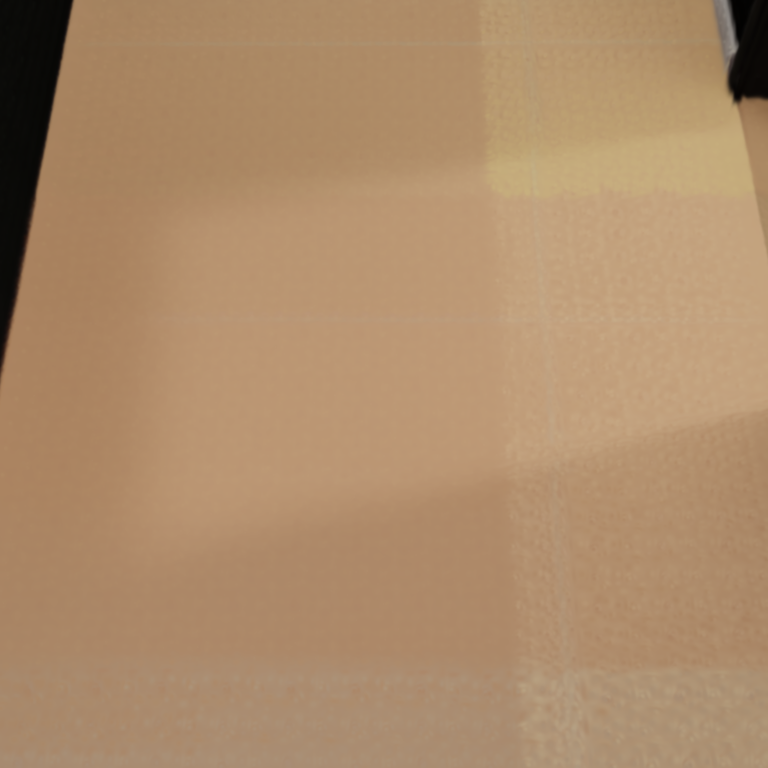}{262}{337}{444}{538} & \qcell{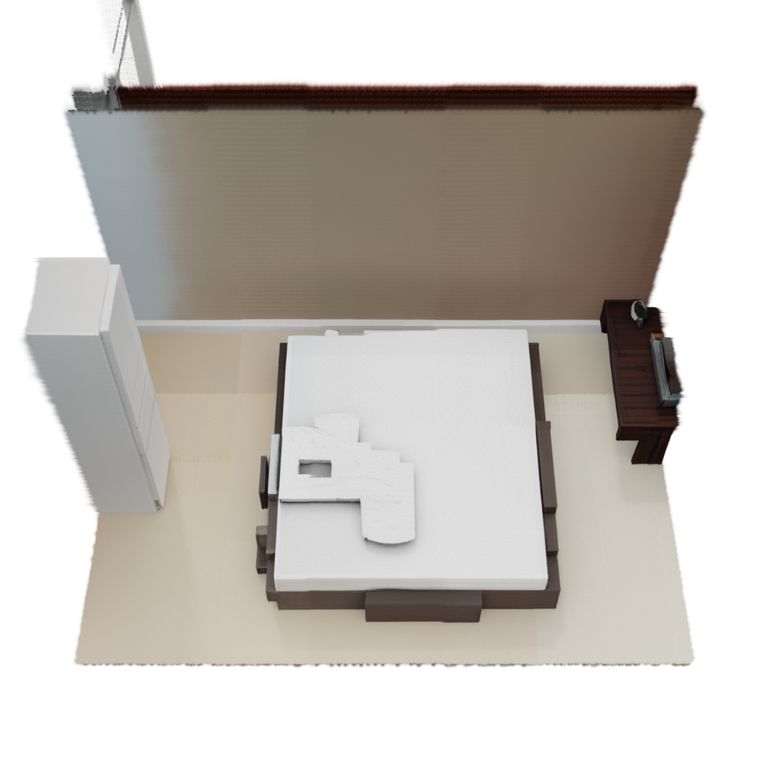}{291}{348}{561}{644} &
      \qcell{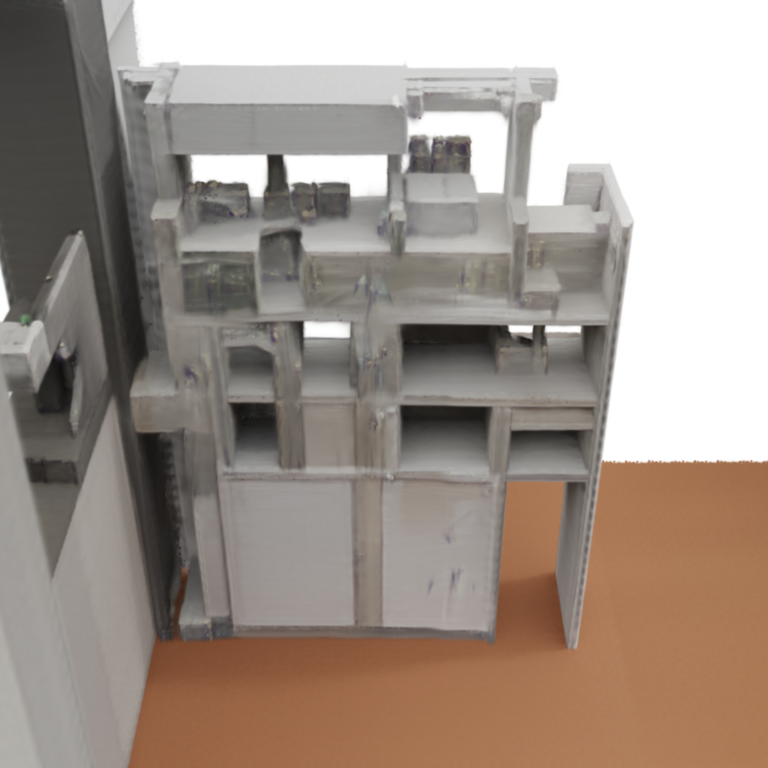}{130}{21}{415}{371} & \qcell{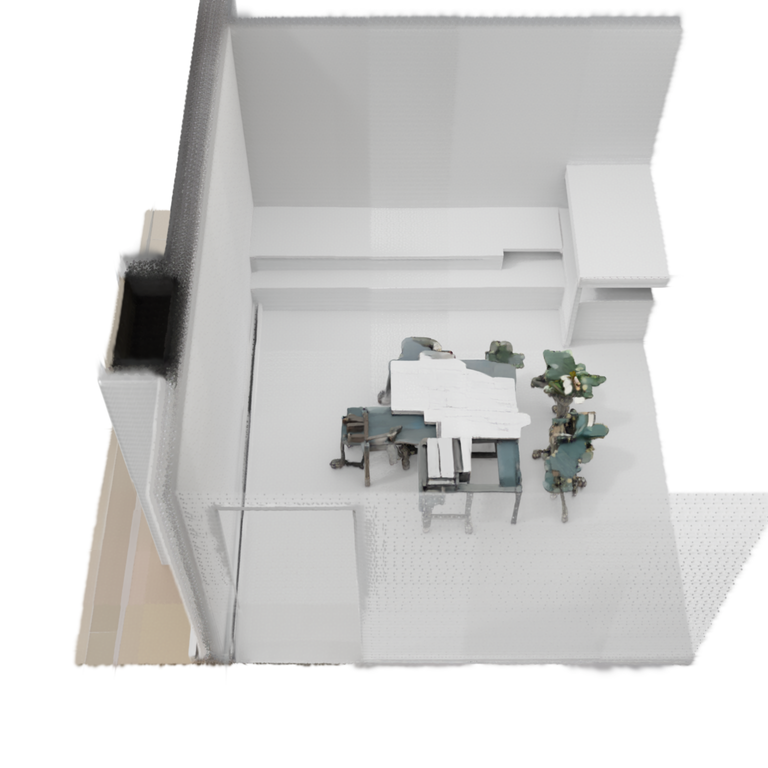}{486}{312}{636}{484}\\[2pt]
    \qlab{Ours} & \qcell{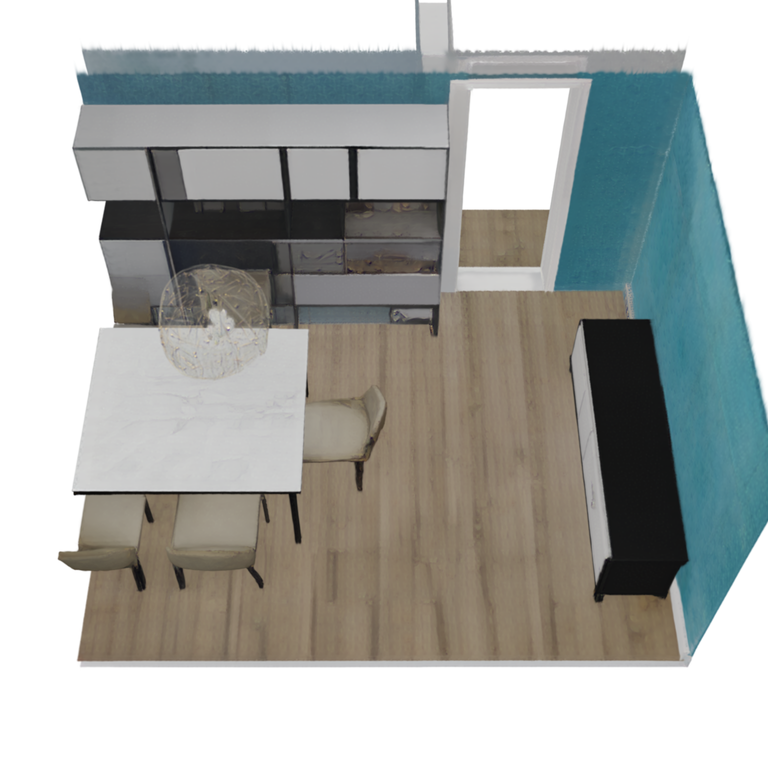}{396}{315}{578}{514} & \qcell{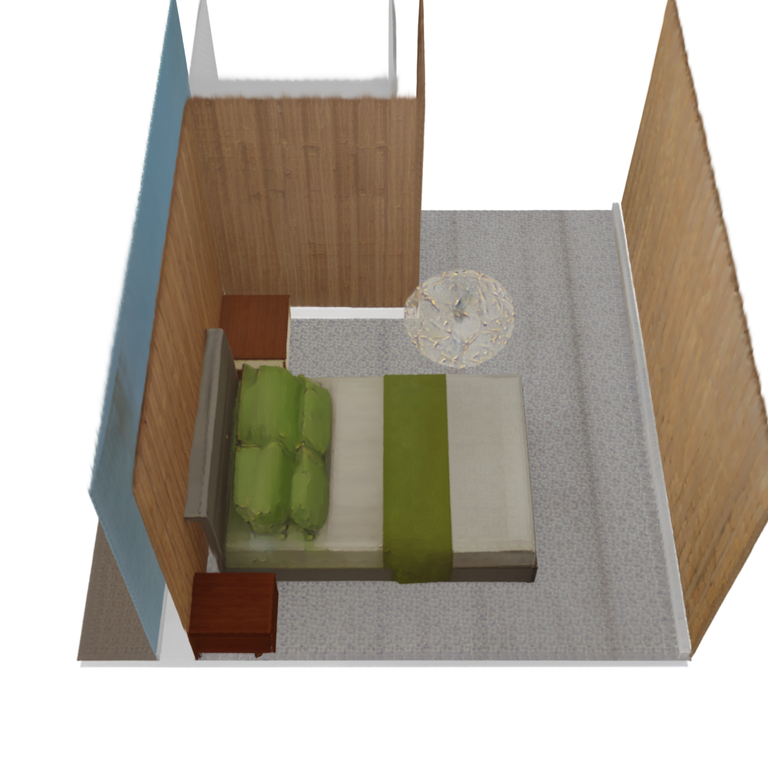}{299}{338}{570}{637} &
      \qcell{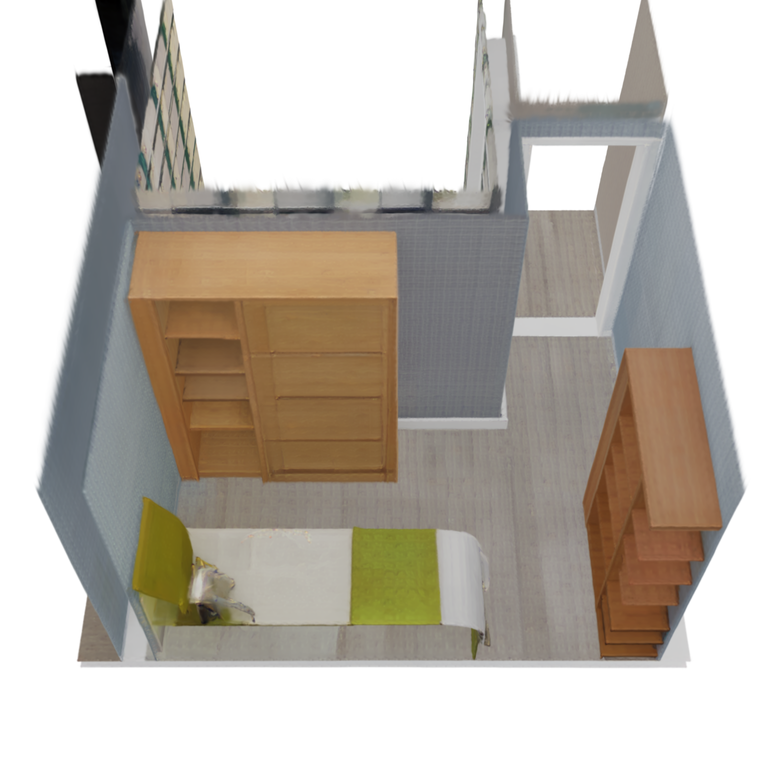}{173}{193}{489}{564} & \qcell{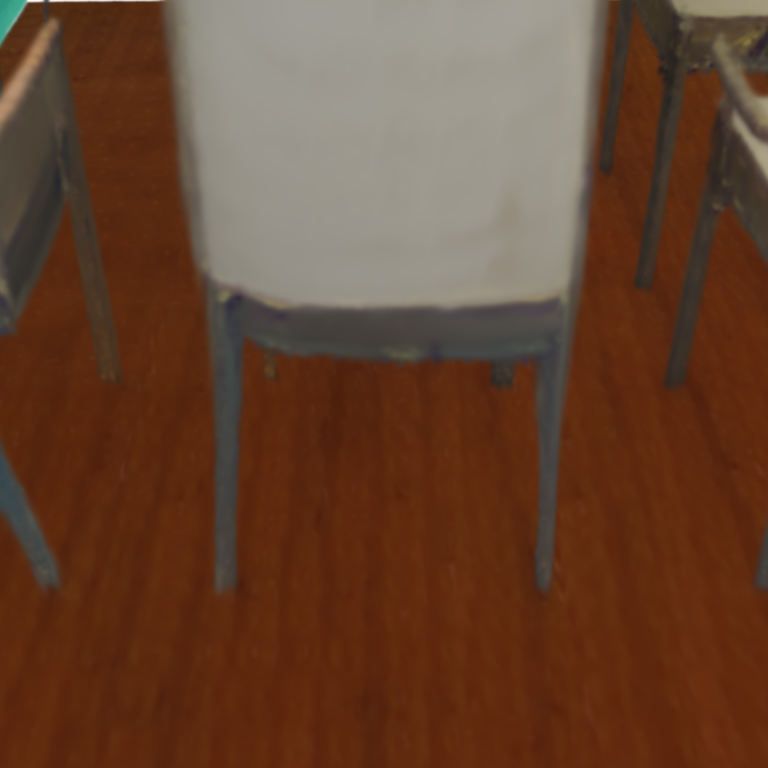}{300}{299}{432}{465}\\
  \end{tabular}
  \vspace{-0.6em}
  \caption{\textbf{Unconditional generation of $4$\,m windows.} Each row shows one method and each column one aspect of the scene. Our method generates complete, textured furniture with consistent materials, such as the bed with matching pillows and runner, and thin structures such as shelf boards and chair legs, whereas the baselines produce blotchy, blurred, or untextured surfaces.}
  \label{fig:qual_uncond}
\end{figure*}

\section{Experiments}
\subsection{Experimental Setup}
\label{sec:setup}
\paragraph{Datasets}
We use the 3D-FRONT split of GaussianGPT~\cite{gaussiangpt2026} (4{,}025 training and 447 held-out houses, ceilings removed) and augment the training houses with their eight rotations and reflections about the vertical axis, each encoded separately. This gives 597k training windows with at least $20\,\%$ of their token cells occupied. For real scans, we use the ScanNet++~\cite{yeshwanth2023scannetpp} 3DGS fits of SceneSplat~\cite{li2025scenesplat}, one $4$\,m window per scene aligned to floor and walls: 200 windows serve as contexts and 300 windows of other scenes as reference.

\paragraph{Baselines}
We sample GaussianGPT~\cite{gaussiangpt2026} with the authors' code, settings, and rollout procedure. For WorldGrow~\cite{li2026worldgrow}, we run its released models, take random $4$\,m windows of its worlds as unconditional samples, and use its block inpainting with fixed context for completion. WorldFlow3D~\cite{joshi2026worldflow3d} denoises all chunks of a fixed extent jointly.

\paragraph{Metrics}
As in WorldGrow, we compute KID~\cite{binkowski2018kid} ($\times10^3$) and FID~\cite{heusel2017fid} between 10 orbit renders of generated windows and of one held-out tile per house, with geometry above $2.4$\,m removed. The reference renders come from the original 3D-FRONT meshes.

\paragraph{Implementation Details}
The denoiser is a DiT~\cite{peebles2023dit} with 24 blocks of width 1{,}024 ($318$\,M parameters). We train for 100k steps at batch size 32 with the shifted cosine schedule ($T=1{,}000$, $s=2$) and Muon~\cite{jordan2024muon}, and continue for 20k steps with a reduced learning rate, in about $40$\,h\,+\,$7$\,h on four GH200 GPUs. We sample with stochastic DDIM ($\eta=1$) and $1{,}000$ steps for a single window and the first anti-diagonal of a rollout, and $K=128$ for every later one.

\subsection{Unconditional Generation}
\label{sec:exp_uncond}
\begin{table}[t]
\centering
\caption{\textbf{Unconditional generation.} Quantitative results of $4$\,m windows on 3D-FRONT~\cite{fu2021front} (447 windows per method, held-out tiles as reference). 95 \% CIs in the supplement.}
\label{tab:uncond}
\vspace{-0.6em}
\scriptsize
\setlength{\tabcolsep}{4pt}
\begin{tabular}{@{}lcc@{}}
\toprule
Method & \kid$\downarrow$ & FID$\downarrow$\\
\midrule
\wfd~\cite{joshi2026worldflow3d} & 56.8 & 63.9\\
\ggpt~\cite{gaussiangpt2026} & 50.6 & 61.0\\
\wg~\cite{li2026worldgrow} & \second{45.0} & \second{53.6}\\
\papername (ours) & \best{13.8} & \best{21.2}\\
\bottomrule
\end{tabular}
\vspace{-0.8em}
\end{table}

As shown in \cref{tab:uncond}, SceneRoll achieves the best KID and FID, with a KID of $13.8$ compared to $45.0$ for the strongest baseline, WorldGrow. \Cref{fig:qual_uncond} shows that WorldFlow3D generates textured furniture but leaves floors and walls gray. GaussianGPT blurs surfaces and breaks thin parts, and WorldGrow generates clean geometry with little texture, whereas ours synthesizes fine textures and thin structures such as chair legs.

\subsection{Scene Completion}
\label{sec:exp_completion}
\newlength{\cpw}\setlength{\cpw}{0.158\textwidth}
\newcommand{\cpcA}[6]{%
  \begin{tikzpicture}[x=\cpw/512, y=-\cpw/512, baseline=(current bounding box.center)]
    \node[anchor=north west, inner sep=0] at (0,0) {\includegraphics[width=\cpw]{figures/fig4_completion/#1}};
    \draw[blue!70!black, line width=1.0pt] (#2,#3) rectangle (#4,#5); \draw[white, line width=0.8pt] ($(#2,#3)+(3.4,3.4)$) rectangle ($(#4,#5)+(-3.4,-3.4)$);
    \node[anchor=north west, inner sep=0] at (282,#6) {\includegraphics[width=0.449\cpw]{figures/fig4_completion/#1_cu}};
    \draw[blue!70!black, line width=0.9pt] (282,#6) rectangle (512,#6+230);
  \end{tikzpicture}}
\newcommand{\cpcL}[6]{%
  \begin{tikzpicture}[x=\cpw/512, y=-\cpw/512, baseline=(current bounding box.center)]
    \node[anchor=north west, inner sep=0] at (0,0) {\includegraphics[width=\cpw]{figures/fig4_completion/#1}};
    \draw[blue!70!black, line width=1.0pt] (#2,#3) rectangle (#4,#5); \draw[white, line width=0.8pt] ($(#2,#3)+(3.4,3.4)$) rectangle ($(#4,#5)+(-3.4,-3.4)$);
    \node[anchor=north west, inner sep=0] at (0,#6) {\includegraphics[width=0.449\cpw]{figures/fig4_completion/#1_cu}};
    \draw[blue!70!black, line width=0.9pt] (0,#6) rectangle (230,#6+230);
  \end{tikzpicture}}
\newcommand{\cpinA}[1]{\raisebox{-0.5\height}{\includegraphics[width=\cpw]{figures/fig4_completion/#1_input}}}
\newcommand{\cpglA}[1]{\rotatebox{90}{\parbox{2\cpw}{\centering\scriptsize #1}}}
\begin{figure*}[t]
  \centering
  \setlength{\tabcolsep}{0.5pt}\renewcommand{\arraystretch}{0.5}%
  \begin{tabular}{@{}c@{\hspace{2pt}}cccccc@{}}
    & {\scriptsize Input} & {\scriptsize \wfd~\cite{joshi2026worldflow3d}} & {\scriptsize \ggpt~\cite{gaussiangpt2026}}
    & {\scriptsize \wg~\cite{li2026worldgrow}} & {\scriptsize \textbf{Ours}} & {\scriptsize GT}\\[2pt]
    \multirow{2}{*}[0.98\cpw]{\cpglA{$25\,\%$ known}} & \cpinA{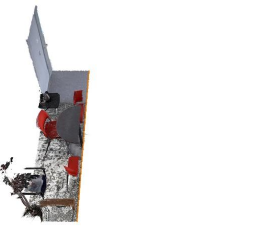} & \cpcA{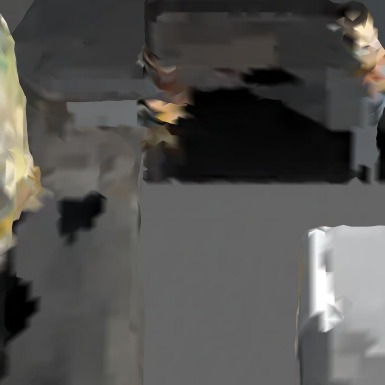}{184}{284}{280}{380}{226} & \cpcA{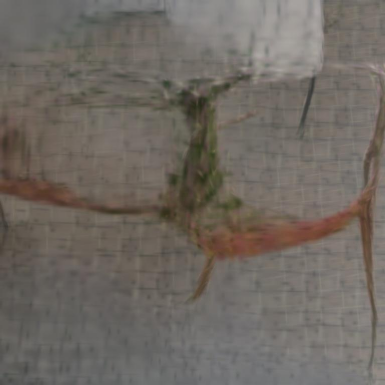}{184}{284}{280}{380}{226}
      & \cpcA{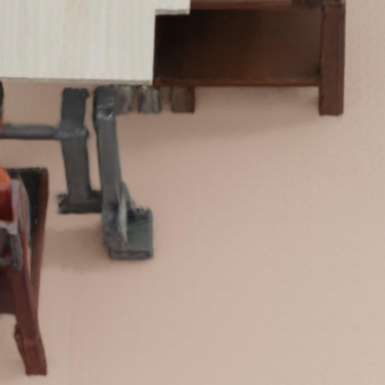}{184}{284}{280}{380}{226} & \cpcA{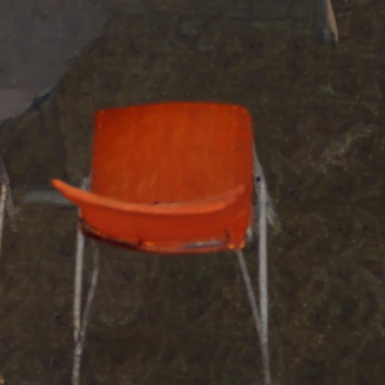}{184}{284}{280}{380}{226} & \cpcA{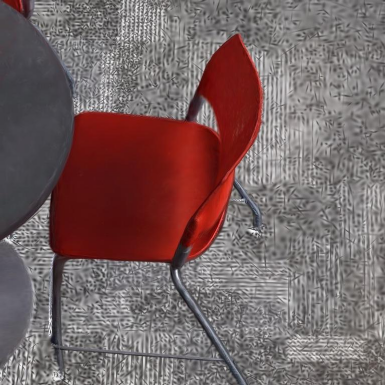}{178}{216}{274}{312}{226}\\\noalign{\vskip 2pt}
    & \cpinA{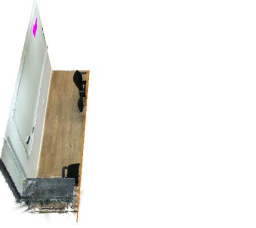} & \cpcA{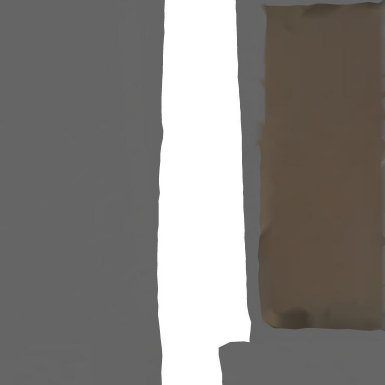}{186}{236}{266}{316}{226} & \cpcA{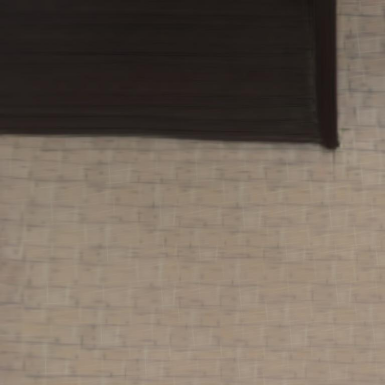}{186}{236}{266}{316}{226}
      & \cpcA{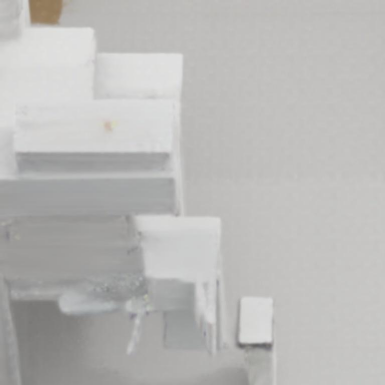}{186}{236}{266}{316}{226} & \cpcA{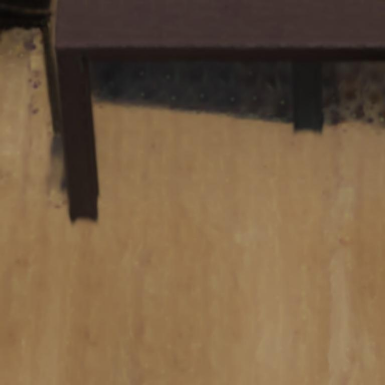}{186}{236}{266}{316}{226} & \cpcA{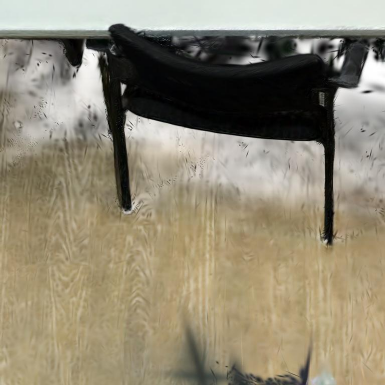}{186}{236}{266}{316}{226}\\\noalign{\vskip 6pt}
    \multirow{2}{*}[0.98\cpw]{\cpglA{$50\,\%$ known}} & \cpinA{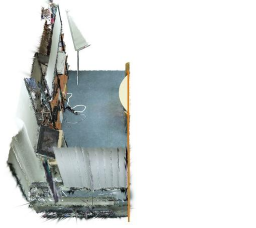} & \cpcL{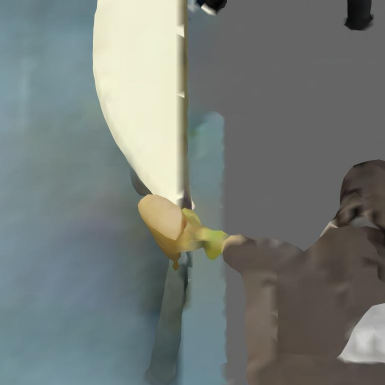}{242}{176}{330}{264}{0} & \cpcL{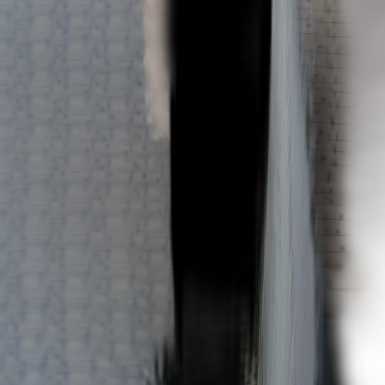}{242}{176}{330}{264}{0}
      & \cpcL{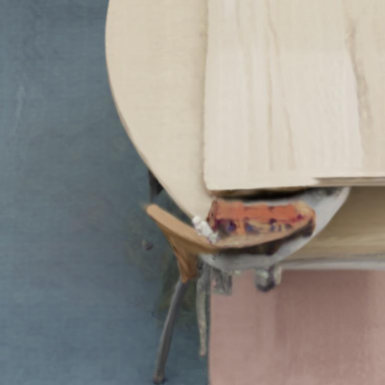}{242}{176}{330}{264}{0} & \cpcL{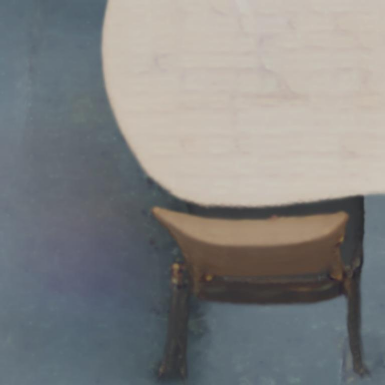}{242}{176}{330}{264}{0} & \cpcL{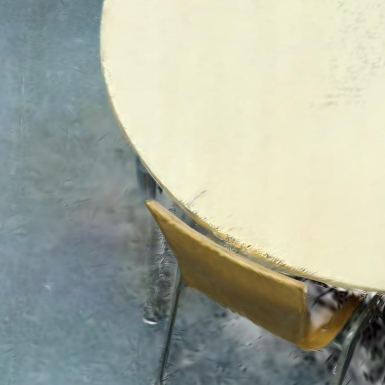}{242}{176}{330}{264}{0}\\\noalign{\vskip 4pt}
    & \cpinA{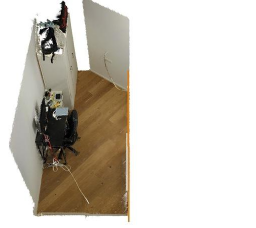} & \cpcL{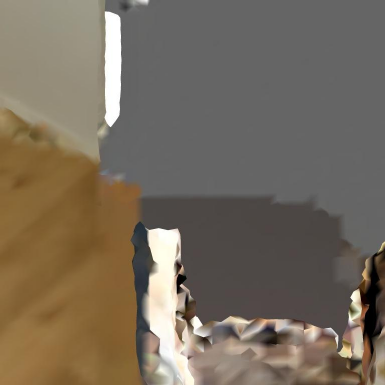}{248}{148}{332}{232}{0} & \cpcL{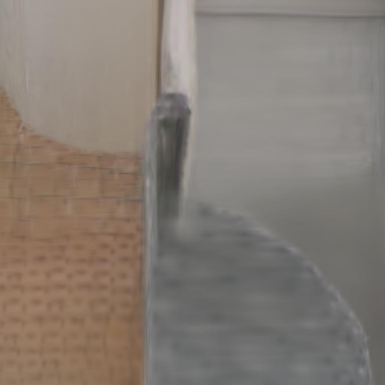}{248}{148}{332}{232}{0}
      & \cpcL{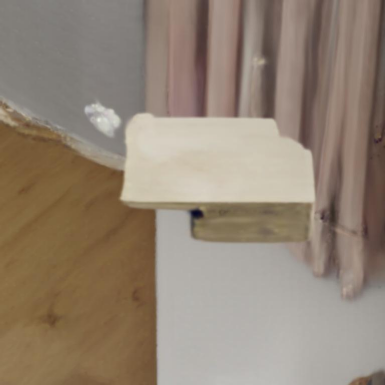}{248}{148}{332}{232}{0} & \cpcL{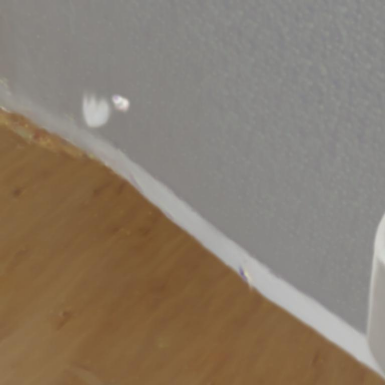}{248}{148}{332}{232}{0} & \cpcL{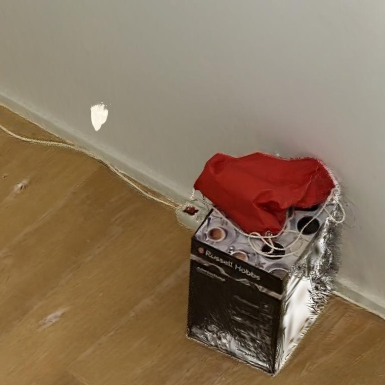}{248}{148}{332}{232}{0}\\
  \end{tabular}
  \vspace{-0.6em}
  \caption{\textbf{Scene completion of real ScanNet++ scans.} Each method is given $25\,\%$ or $50\,\%$ of a window as context. Our method continues floor and walls and furnishes the unknown part with fitting, textured furniture. The baselines leave it gray, blurred, or sparsely furnished. The orange line marks the border between the given context (left) and the part each method generates (right).}
  \label{fig:qual_completion}
  \vspace{-0.6em}
\end{figure*}

\begin{table}[t]
\centering
\caption{\textbf{Scene completion.} Quantitative results with $25\,\%$ and $50\,\%$ of a window as context on held-out 3D-FRONT tiles (left) and real ScanNet++ scans (right), on which no model was trained. 95 \% CIs in the supplement.}
\label{tab:completion}
\vspace{-0.6em}
\scriptsize
\setlength{\tabcolsep}{3pt}
\begin{tabular}{@{}lcccccc@{}}
\toprule
& \multicolumn{2}{c}{3D-FRONT \kid$\downarrow$} & \multicolumn{4}{c}{ScanNet++}\\
\cmidrule(lr){2-3}\cmidrule(l){4-7}
& & & \multicolumn{2}{c}{LPIPS$\downarrow$} & \multicolumn{2}{c}{\kid$\downarrow$}\\
Method & $25\,\%$ & $50\,\%$ & $25\,\%$ & $50\,\%$ & $25\,\%$ & $50\,\%$\\
\midrule
\wfd~\cite{joshi2026worldflow3d} & 43.9 & 39.5 & 0.141 & 0.118 & 39.7 & \second{25.7}\\
\ggpt~\cite{gaussiangpt2026} & 44.6 & 42.6 & \second{0.132} & \second{0.112} & \second{32.0} & 29.8\\
\wg~\cite{li2026worldgrow} & \second{23.1} & \second{17.1} & 0.139 & 0.113 & 33.5 & 28.0\\
\papername (ours) & \best{12.2} & \best{11.4} & \best{0.123} & \best{0.103} & \best{31.8} & \best{24.2}\\
\bottomrule
\end{tabular}
\vspace{-0.8em}
\end{table}

SceneRoll completes scenes with the same weights by setting the level of known tokens to zero. Each method is given the first $25\,\%$ or $50\,\%$ of a held-out 3D-FRONT tile along one axis, or of a real ScanNet++ window. As shown in \cref{tab:completion}, SceneRoll completes 3D-FRONT tiles with a KID $1.5$--$1.9\times$ lower than WorldGrow and more than $3\times$ lower than WorldFlow3D and GaussianGPT. On real ScanNet++ scans, which none of the models saw during training, it reconstructs the withheld part with the lowest LPIPS at both fractions. In KID, it is ahead of WorldFlow3D with $25\,\%$ known and of GaussianGPT and WorldGrow with $50\,\%$ known. In \cref{fig:qual_completion}, WorldFlow3D leaves floors and walls gray, GaussianGPT produces blurry or floating blobs, and WorldGrow adds sparse, blocky furniture, whereas SceneRoll continues the context with fitting, textured furniture.

\subsection{Scene Extension}
\label{sec:exp_rollout}
\begin{figure*}[t]
  \centering
  \definecolor{nfnear}{RGB}{18,32,104}\definecolor{nffar}{RGB}{61,139,242}%
  \newcommand{\nfv}[3]{\tikz[remember picture,baseline=(nf#2.base)]\node[inner sep=0,outer sep=0](nf#2){{\setlength{\fboxsep}{0pt}\setlength{\fboxrule}{1pt}\fcolorbox{#1}{white}{\includegraphics[width=\dimexpr#3-2pt\relax]{figures/fig5_extension/#2}}}};}%
  \newcommand{\nft}[1]{\tikz[remember picture,baseline=(nf#1.base)]\node[inner sep=0,outer sep=0](nf#1){\includegraphics[width=\nfc]{figures/fig5_extension/#1}};}%
  \newcommand{\nfrl}[2]{\rotatebox{90}{\parbox{#1}{\centering\small #2}}}%
  \newlength{\nfc}\setlength{\nfc}{0.2385\textwidth}%
  \setlength{\tabcolsep}{2.5pt}\renewcommand{\arraystretch}{0}%
  \begin{tabular}{@{}ccccc@{}}
    & {\small \wfd~\cite{joshi2026worldflow3d}}\rule[-3pt]{0pt}{10pt} & {\small \ggpt~\cite{gaussiangpt2026}} & {\small \wg~\cite{li2026worldgrow}} & {\small \papername}\\
    \nfrl{0.75\nfc}{Rollout} & \nft{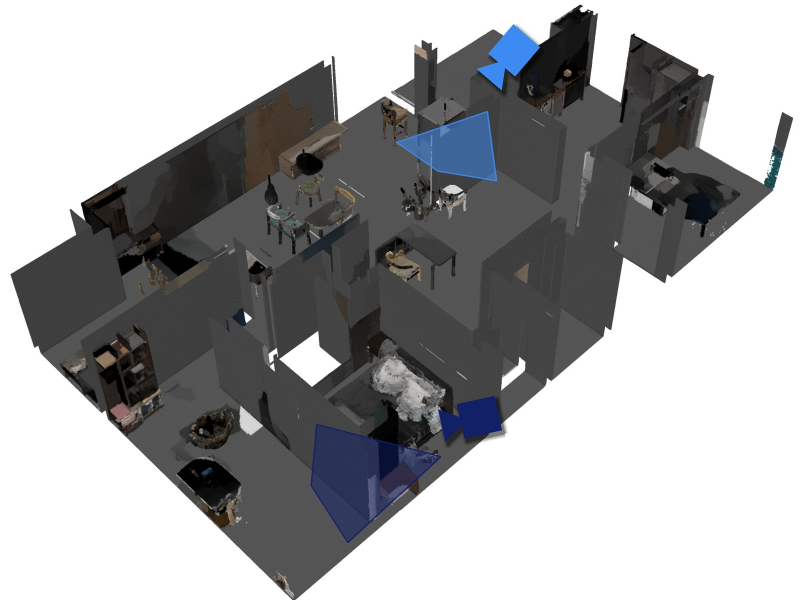} & \nft{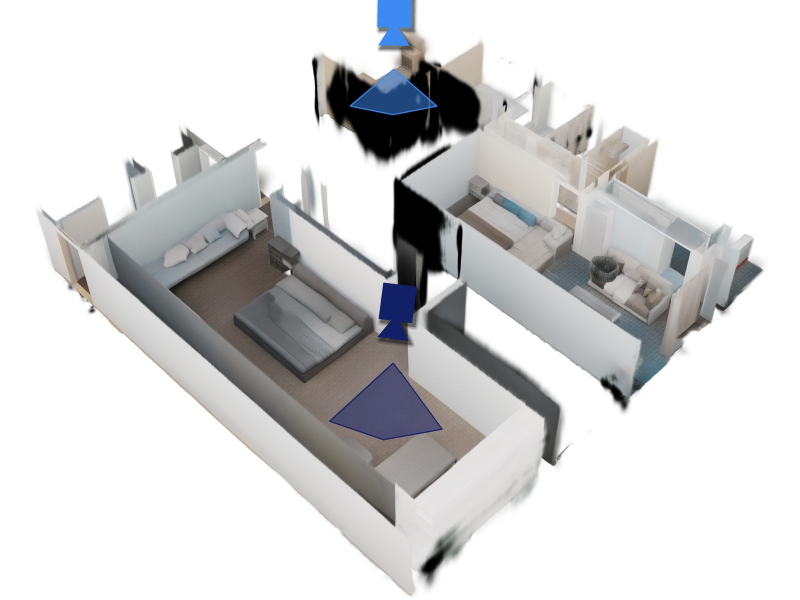} &
      \nft{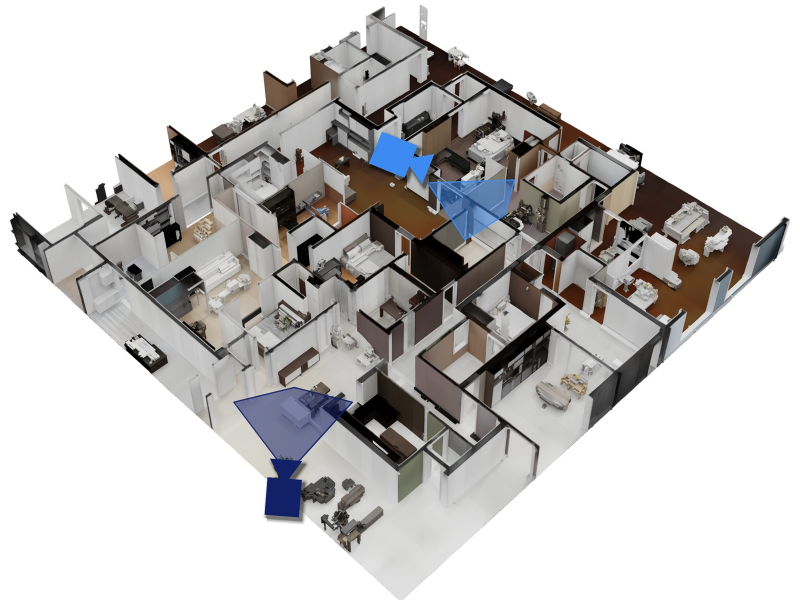} & \nft{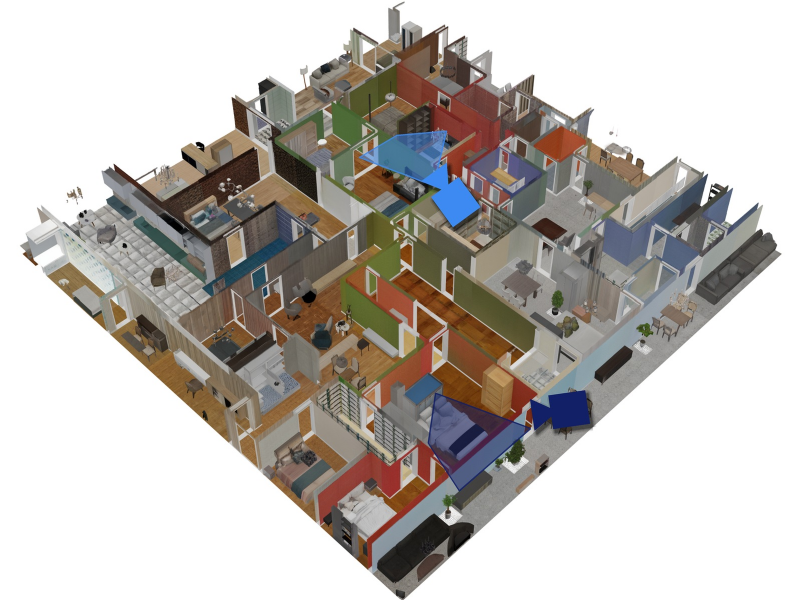}\\[2pt]
    \nfrl{0.5\nfc}{Near} & \nfv{nfnear}{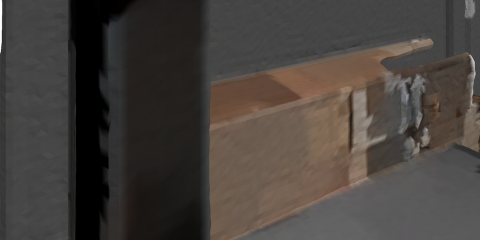}{\nfc} & \nfv{nfnear}{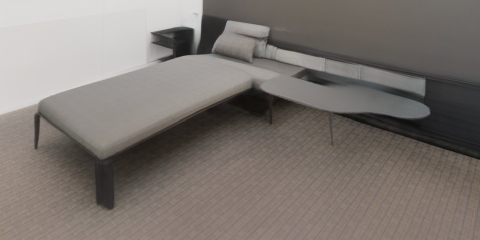}{\nfc} & \nfv{nfnear}{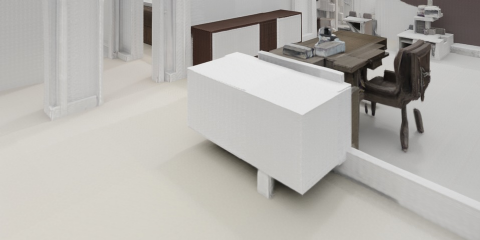}{\nfc} & \nfv{nfnear}{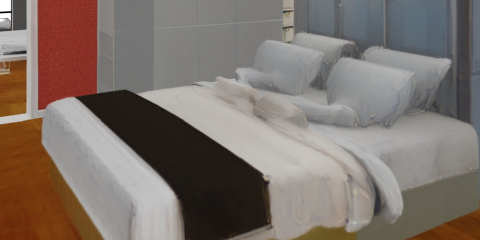}{\nfc}\\[2pt]
    \nfrl{0.5\nfc}{Far} & \nfv{nffar}{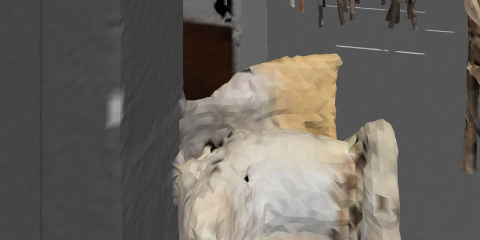}{\nfc} & \nfv{nffar}{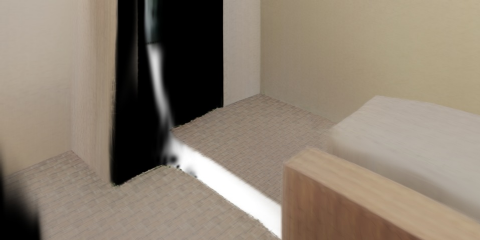}{\nfc} & \nfv{nffar}{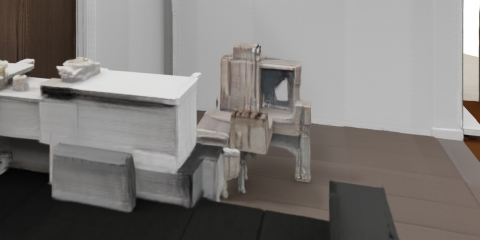}{\nfc} & \nfv{nffar}{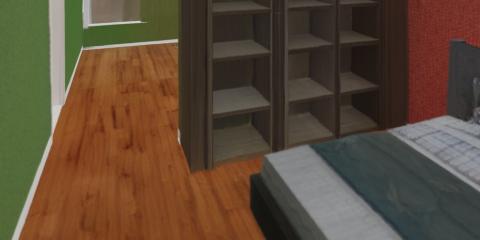}{\nfc}\\
  \end{tabular}%
  \begin{tikzpicture}[remember picture,overlay,line width=0.8pt]
    \coordinate (cn) at ($(nfwf3d_top.north west)+(0.5509\nfc,-0.5305\nfc)$); \coordinate (cf) at ($(nfwf3d_top.north west)+(0.6102\nfc,-0.0990\nfc)$);
    \draw[nfnear,dashed] (cn) -- (cn |- nfwf3d_near.north);
    \coordinate (g) at ($(nfwf3d_top.south east)+(2.5pt,-1pt)$);
    \draw[nffar,dashed] (cf) -- (g) -- (g |- {$(nfwf3d_far.north)+(0,-0.15\nfc)$}) -- ($(nfwf3d_far.north east)+(0,-0.15\nfc)$);
    \coordinate (cn) at ($(nfggpt_top.north west)+(0.4905\nfc,-0.4225\nfc)$); \coordinate (cf) at ($(nfggpt_top.north west)+(0.4913\nfc,-0.0564\nfc)$);
    \draw[nfnear,dashed] (cn) -- (cn |- nfggpt_near.north);
    \coordinate (g) at ($(nfggpt_top.south east)+(2.5pt,-1pt)$);
    \draw[nffar,dashed] (cf) -- (g) -- (g |- {$(nfggpt_far.north)+(0,-0.15\nfc)$}) -- ($(nfggpt_far.north east)+(0,-0.15\nfc)$);
    \coordinate (cn) at ($(nfwg_top.north west)+(0.3570\nfc,-0.5736\nfc)$); \coordinate (cf) at ($(nfwg_top.north west)+(0.5340\nfc,-0.2106\nfc)$);
    \draw[nfnear,dashed] (cn) -- (cn |- nfwg_near.north);
    \coordinate (g) at ($(nfwg_top.south east)+(2.5pt,-1pt)$);
    \draw[nffar,dashed] (cf) -- (g) -- (g |- {$(nfwg_far.north)+(0,-0.15\nfc)$}) -- ($(nfwg_far.north east)+(0,-0.15\nfc)$);
    \coordinate (cn) at ($(nfours_top.north west)+(0.6642\nfc,-0.5173\nfc)$); \coordinate (cf) at ($(nfours_top.north west)+(0.5412\nfc,-0.2143\nfc)$);
    \draw[nfnear,dashed] (cn) -- (cn |- nfours_near.north);
    \coordinate (g) at ($(nfours_top.south east)+(2.5pt,-1pt)$);
    \draw[nffar,dashed] (cf) -- (g) -- (g |- {$(nfours_far.north)+(0,-0.15\nfc)$}) -- ($(nfours_far.north east)+(0,-0.15\nfc)$);
  \end{tikzpicture}%
  \vspace{-0.4em}
  \caption{\textbf{Near and far from the first window.} Overview of each scene from the corner of the first window (top) and eye-height views at the near (blue) and far (light blue) cameras. Scene sizes: WorldFlow3D $14.1\times8.4$\,m (generated jointly, for reference), GaussianGPT $14\times14$\,m, WorldGrow and ours $26\times26$\,m. Far from the first window, GaussianGPT’s scenes break apart and WorldGrow’s become darker, while SceneRoll keeps a consistent style.}

  \label{fig:nearfar}
  \vspace{-0.6em}
\end{figure*}
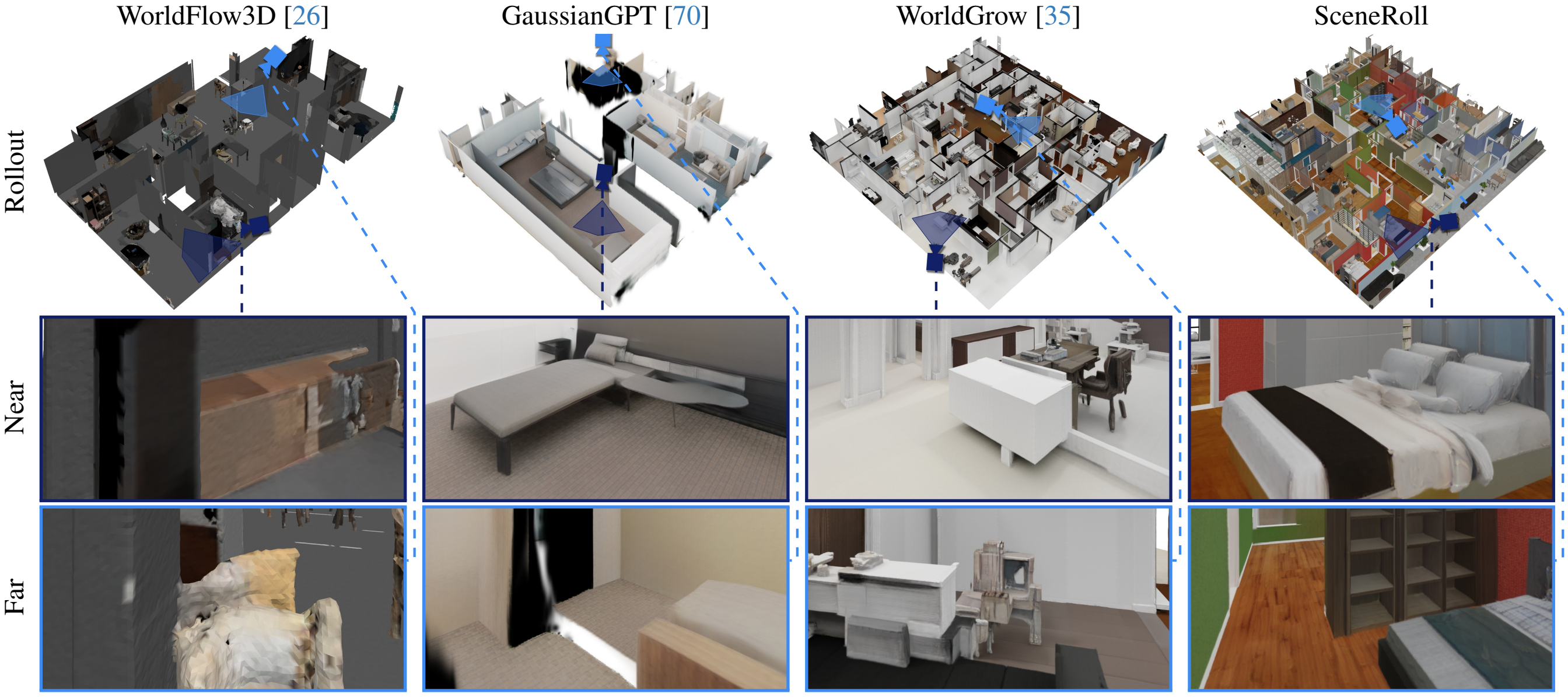

\begin{table*}[t]
\centering
\caption{\textbf{Scene extension.} Quantitative results on 100 scenes each of $6\times6$ and $12\times12$ windows. Our method outperforms both baselines in all metrics. Its drift shows no trend with distance (slope 0.00), and a classifier separates its far from its near windows least reliably. 95 \% CIs in the supplement. WorldFlow3D is not listed, since it denoises a fixed extent jointly and has no extension mode in its paper.}
\label{tab:extension}
\vspace{-0.6em}
\footnotesize
\setlength{\tabcolsep}{2.6pt}
\resizebox{\textwidth}{!}{%
\begin{tabular}{@{}lccccccccccc@{}}
\toprule
& \multicolumn{5}{c}{Quality (average over all windows)} & \multicolumn{5}{c}{Stability}\\
\cmidrule(lr){2-6}\cmidrule(l){7-11}
& \multicolumn{3}{c}{Appearance} & \multicolumn{2}{c}{Layout} & \multicolumn{3}{c}{Drift$\downarrow$} & & \\
\cmidrule(lr){2-4}\cmidrule(lr){5-6}\cmidrule(lr){7-9}
Method & \kid$\downarrow$ & FID$\downarrow$ & KID$_\text{DINOv2}{\times}10\!\downarrow$ & \kid$\downarrow$ & FID$\downarrow$ & Incep. & DINOv2 & color-n. & Slope$\downarrow$ & Near/far acc.$\downarrow$\\
\midrule
\multicolumn{11}{@{}l}{\emph{$6\times6$ windows, $14$\,m}}\\
\ggpt~\cite{gaussiangpt2026}  & 82.5 & 99.7 & 73.1 & 77.9 & 113.9 & 23.6 & 31.1 & 26.2 & 3.14 & 0.67\\
\wg~\cite{li2026worldgrow}  & 46.5 & 51.9 & 28.4 & 59.7 & 69.4 & 0.67 & 0.27 & 0.56 & 0.11 & 0.68\\
SceneRoll & \best{17.7} & \best{22.3} & \best{9.6} & \best{37.7} & \best{57.9} & \best{0.11} & \best{0.06} & \best{0.11} & $\mathbf{-0.05}$ & \best{0.58}\\
\midrule
\multicolumn{11}{@{}l}{\emph{$12\times12$ windows, $26$\,m}}\\
\wg~\cite{li2026worldgrow}  & 43.2 & 48.8 & 27.1 & 56.6 & 67.7 & 2.83 & 1.21 & 1.87 & 0.17 & 0.80\\
\papername & \best{18.7} & \best{23.2} & \best{10.0} & \best{35.2} & \best{56.4} & \best{0.39} & \best{0.24} & \best{0.36} & \best{0.00} & \best{0.65}\\
\bottomrule
\end{tabular}}
\vspace{-0.8em}
\end{table*}

\paragraph{Evaluation Protocol} We group windows by their lattice distance $d$ into the \emph{first} window ($d=0$), \emph{near} windows ($1\le d\le2$), and \emph{far} windows ($d\ge6$). For quality, we average KID over all windows of a scene, and report the FID of all windows, the KID with DINOv2 features~\cite{oquab2023dinov2,stein2023exposing}, and a \emph{layout KID} between top-down depth renders of generated and held-out windows. To measure stability, we follow long video generation, which compares the start and the end of each generated video~\cite{zhang2025framepack,rollingforcing2025}. The \emph{drift} is the KID between a method's own far windows and its own windows closest to the first window. It is zero in expectation if the output does not depend on the distance. We also report the slope of the drift per window of distance and, as a classifier two-sample test~\cite{lopezpaz2017c2st}, the accuracy of a linear classifier that separates a method's far windows from its near windows, which is $0.5$ if the two are indistinguishable.

\begin{figure}[t]
  \centering
  \includegraphics[width=\linewidth]{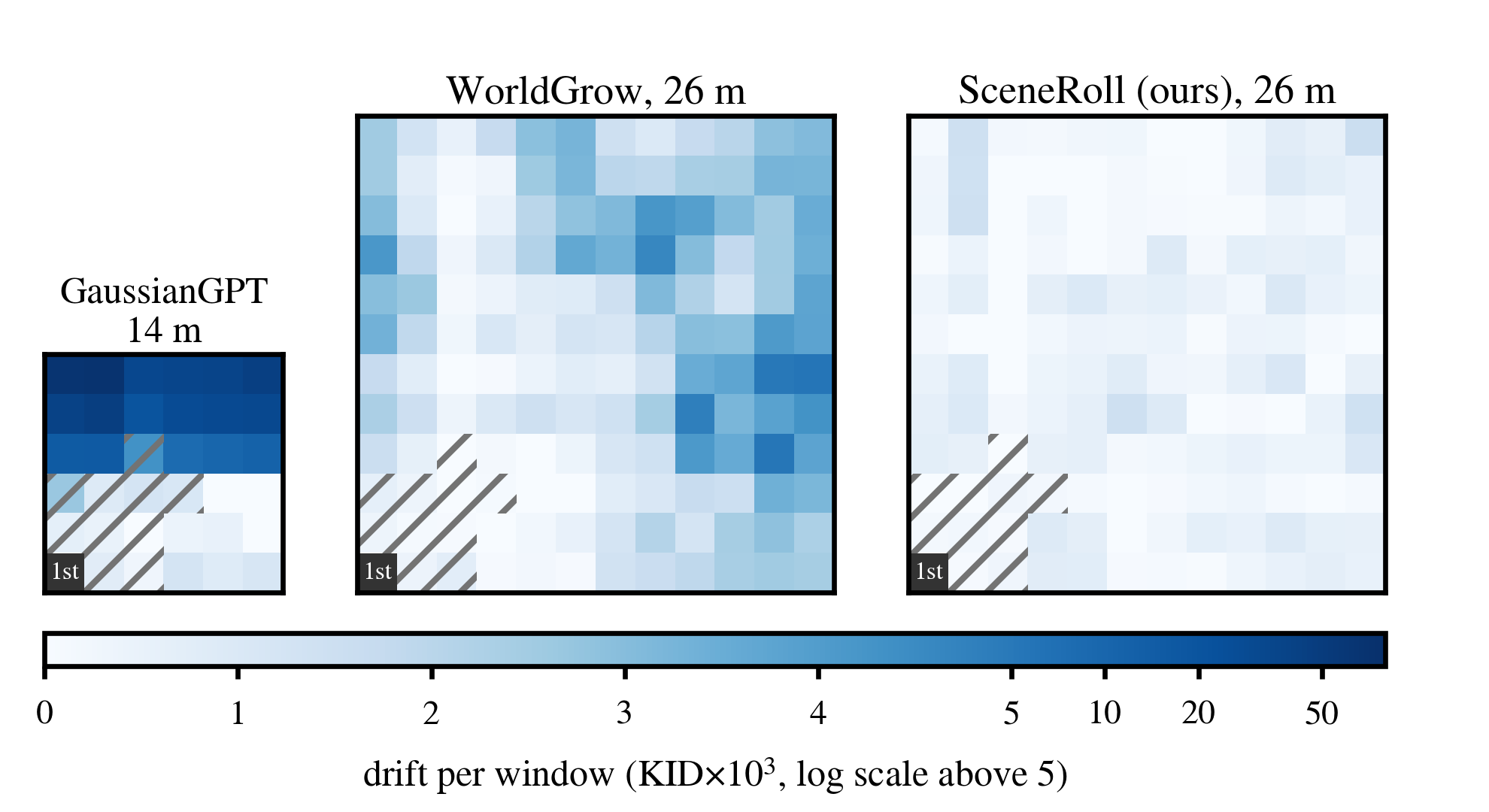}
  \vspace{-1.6em}
  \caption{\textbf{Drift per window.} KID against the same-type windows closest to the first window (bottom left) for $14$\,m GaussianGPT and $26$\,m WorldGrow and SceneRoll scenes. GaussianGPT drifts an order of magnitude more, WorldGrow's drift grows with distance, and ours stays close to zero.}
  \label{fig:stability}
  \vspace{-0.6em}
\end{figure}

\paragraph{Quantitative Results} As shown in \cref{tab:extension}, SceneRoll outperforms both baselines on every quality and stability metric. Its KID is $2.3$--$2.7\times$ lower than that of the best baseline, and its layout KID is $37-38\,\%$ lower. Its drift shows no trend with distance (slope $0.00$ per window, \cref{fig:stability}), and a classifier separates its far from its near windows with the lowest accuracy of all methods (0.58 vs. 0.67–0.68).

\paragraph{Failure Modes of the Baselines} GaussianGPT degrades with distance: its KID nearly doubles from the first to the far windows, its drift reaches $23.6$, and almost a third of its far windows are empty. WorldGrow drifts more slowly but steadily, from $0.74$ at $3$--$5$ windows to $2.83$ at $16$--$22$ windows, seven times ours, with about twice our KID at every distance. Its layouts are implausible already in the first window: $82$--$89\,\%$ of its room area lies in open spaces larger than the 99th percentile of real rooms ($45.6$\,m$^2$), compared to $12$--$13\,\%$ for SceneRoll (\cref{fig:nearfar}).

\paragraph{Runtime} As every window after the first has the same cost, our runtime grows linearly with the area: a $16\times16$\,m scene takes about $14$\,min on an A100 including decoding ($0.06$\,min/m$^2$), compared to $0.26$\,min/m$^2$ for WorldGrow and $0.8$--$1.2$\,min/m$^2$ for GaussianGPT. WorldFlow3D requires $0.26$\,min/m$^2$ for a $14\times14$\,m scene, and its cost per m$^2$ grows with the extent.

\subsection{Ablation Study}
\label{sec:exp_ablation}
\begin{table}[t]
\centering
\caption{\textbf{Ablation of the wavefront components.} We use a 95\,M model (see supplements), trained with or without \wff (WF) and sampled with our sampler or, in row~4, by sequential outpainting at equal compute. Extension on 100 worlds of $6\times6$ windows. Rise: KID at $d\geq6$ minus KID of the first window.}
\label{tab:ablation}
\vspace{-0.6em}
\scriptsize
\setlength{\tabcolsep}{3pt}
\begin{tabular}{@{}lllccc@{}}
\toprule
& Training & Sampler & KID$\downarrow$ & Layout$\downarrow$ & Rise$\downarrow$\\
\midrule
(1) & WF & Wavefront & \textbf{20.6} & \textbf{38.9} & \textbf{1.4}\\
(2) & WF, two-stage & Wavefront & 27.6 & 45.3 & 7.8\\
(3) & w/o WF & Wavefront & 41.2 & 65.3 & 28.3\\
(4) & w/o WF & Sequential & 31.4 & 52.8 & 13.2\\
\bottomrule
\end{tabular}
\end{table}

We ablate the wavefront components with a $95$\,M denoiser trained with the same recipe as the full model and evaluate extension on $100$ worlds of $6\times6$ windows. \Cref{tab:ablation} compares the variants, and \cref{tab:ablation_dist} resolves the KID of rows~1 and~3 by the distance $d$ from the first window.

\paragraph{Wavefront Forcing} Training without wavefront maps ($w_\text{wave}=0$ in \cref{eq:mix}, row~3) roughly doubles the extension KID ($41.2$ \vs $20.6$). \Cref{tab:ablation_dist} shows where this comes from. The first window is as good as ours, since it has no context. With every further anti-diagonal the gap grows. Without \wff, the KID thus rises by $28.3$ toward far windows, whereas ours stays flat ($+1.4$ [$-2.2$, $4.5$]). \wff therefore prevents the degradation that otherwise accumulates over the rollout.

\paragraph{Sampler Design} Sequential outpainting, which conditions each window on its clean overlap, cannot replace \wff. Without it, its KID also rises toward far windows ($13.2$ [$8.4$, $18.8$], row~4) and stays far above ours ($31.4$ \vs $20.6$). We analyze the sampler with Wavefront Forcing and the time a cell stays revisable in the supplement.

\paragraph{Joint Generation} Generating occupancy first and features second, as in TRELLIS~\cite{xiang2024trellis}, with two $45$\,M denoisers (row~2) raises the KID by $7.0$ [$4.9$, $8.8$] and the layout KID by $6.4$ [$4.0$, $9.0$], and the KID rises by $7.8$ toward far windows. A likely reason is that the fixed occupancy can no longer adapt to the features, whereas joint denoising refines both together.

\begin{table}[t]
\centering
\caption{\textbf{Extension KID by distance from the first window.} Results for the $95$\,M models of \cref{tab:ablation} on $100$ worlds
($6\times6$ windows), KID$\times10^3$.}
\label{tab:ablation_dist}
\vspace{-0.6em}
\scriptsize
\setlength{\tabcolsep}{4pt}
\begin{tabular}{@{}lccc@{}}
\toprule
& \multicolumn{2}{c}{KID} & $\Delta$ (95\% CI)\\
\cmidrule(lr){2-3}\cmidrule(l){4-4}
Distance & Ours & w/o WF & Ours $-$ w/o WF\\
\midrule
$d=0$        & 19.2 & 18.6 & $+0.5$ [$-3.0$, $4.0$]\\
$d=1$--$2$   & 22.2 & 31.2 & $\mathbf{-9.0}$ [$-13.6$, $-4.6$]\\
$d=3$--$5$   & 20.3 & 40.3 & $\mathbf{-20.0}$ [$-24.8$, $-15.6$]\\
$d\geq6$     & 20.6 & 47.0 & $\mathbf{-26.4}$ [$-32.2$, $-21.1$]\\
\bottomrule
\end{tabular}
\vspace{-0.8em}
\end{table}

\subsection{Limitations}

A window sees only its 4\,m neighborhood, so room sizes, doors, and room order cannot be specified, \eg, by a floor plan, which could enter as one more known input. Scenes have a single floor; stacking windows vertically could extend the lattice to multi-story buildings. Finally, real scans~\cite{seen2scene2026} could broaden our 3D-FRONT prior.
\section{Conclusion}

We have presented SceneRoll, which applies Diffusion Forcing to a dense canvas of structured latents to generate unbounded 3D Gaussian scenes. Our wavefront sampler keeps overlaps partially noisy until their last window at a constant cost per window, and Wavefront Forcing trains on these noise levels. A single model thus generates, completes, and extends scenes, outperforming prior work with substantially reduced drift. We believe this is a promising step toward large, explorable 3D worlds.
\section*{Acknowledgements}

{\setlength{\parfillskip}{0pt plus 1fil}
This work was supported by the European Research Council (ERC)
through the Consolidator Grant Gen3D (101171131).\par}
{
    \small
    \bibliographystyle{ieeenat_fullname}
    \bibliography{main}
}

\clearpage
\setcounter{page}{1}
\maketitlesupplementary
\appendix

\section{Supplementary Video}
\label{sec:supp_video}

Please watch the supplementary video for a comprehensive impression of our results. It opens with fly-overs and an eye-level fly-through of a generated scene, explains the method with animations of the latent canvas, the wavefront sampler, and \wff, shows unconditional generation, completion on 3D-FRONT and on real ScanNet++ scans, and scene extension in comparison with the baselines.

\section{Sampler Analysis}
\label{sec:supp_sampler}
\begin{table*}[t]
\centering
\caption{\textbf{Training $\times$ sampler.} Extension \kid of the $95$\,M model on the $100$ worlds of \cref{tab:ablation} at equal compute. With \wff, neither sampler rises toward far windows, and the wavefront sampler has the lowest KID. Bands: mean KID over the windows with $d=i+j$ in the band; rise: $d\geq6$ minus $d=0$. Bottom: paired differences, variant minus reference, so positive values favor \wff training or the wavefront sampler; 95\,\% world-bootstrap intervals.}
\label{tab:supp_sampler}
\vspace{-0.6em}
\scriptsize
\setlength{\tabcolsep}{4pt}
\begin{tabular}{@{}llcccccccc@{}}
\toprule
Training & Sampler & KID$\downarrow$ & Layout KID$\downarrow$ & $d=0$ & $d=1$--$2$ & $d=3$--$5$ & $d\geq6$ & Rise\\
\midrule
WF     & Wavefront  & 20.6 \ci{19.2}{22.1} & 38.9 \ci{36.8}{40.9} & 19.2 & 22.2 & 20.3 & 20.6 & $+1.4$ \ci{-2.2}{4.5}\\
WF     & Sequential & 23.1 \ci{21.5}{24.8} & 40.4 \ci{38.4}{42.5} & 22.1 & 26.6 & 24.0 & 21.2 & $-1.0$ \ci{-4.5}{2.3}\\
w/o WF & Wavefront  & 41.2 \ci{37.5}{45.2} & 65.3 \ci{61.7}{69.2} & 18.6 & 31.2 & 40.3 & 47.0 & $+28.3$ \ci{23.5}{33.8}\\
w/o WF & Sequential & 31.4 \ci{28.4}{34.6} & 52.8 \ci{48.8}{56.9} & 21.5 & 26.1 & 30.5 & 34.7 & $+13.2$ \ci{8.4}{18.8}\\
\midrule
\multicolumn{2}{@{}l}{Paired difference} & $\Delta$KID & $\Delta$Layout KID\\
\cmidrule(r){1-2}\cmidrule(lr){3-3}\cmidrule(lr){4-4}
\multicolumn{2}{@{}l}{w/o WF $-$ WF, wavefront}           & $+20.6$ \ci{16.7}{24.9} & $+26.3$ \ci{22.4}{30.5}\\
\multicolumn{2}{@{}l}{w/o WF $-$ WF, sequential}          & $+8.2$ \ci{5.1}{11.6}   & $+12.4$ \ci{8.6}{16.5}\\
\multicolumn{2}{@{}l}{Sequential $-$ wavefront, WF}       & $+2.5$ \ci{0.1}{4.7}      & $+1.4$ \ci{-1.4}{4.4}\\
\multicolumn{2}{@{}l}{Sequential $-$ wavefront, w/o WF}   & $-9.8$ \ci{-14.9}{-4.9}   & $-12.5$ \ci{-17.9}{-7.2}\\
\bottomrule
\end{tabular}
\end{table*}

\begin{figure}[t]
\centering
\includegraphics[width=\linewidth]{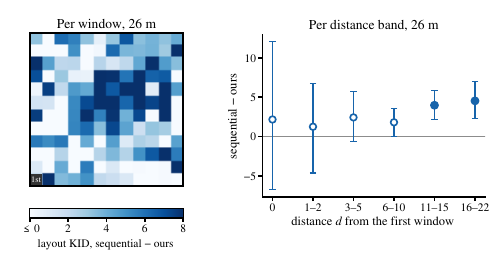}
\caption{\textbf{Layout gap of sequential outpainting.} Layout KID of sequential outpainting minus ours on $26$\,m scenes of the final model ($100$ paired worlds). Darker blue favors ours more strongly, and white marks no advantage for ours ($\leq0$). Left: per window, with the first window marked ``1st''. Right: per distance band with 95\,\% intervals. Filled markers exclude zero.}
\label{fig:supp_sampler_gap}
\end{figure}

With \wff, the KID does not rise toward far windows, neither for the wavefront sampler nor for sequential outpainting. Without it, it rises for both (\cref{tab:supp_sampler}). The wavefront sampler further improves the generated content. With the same \wff weights and equal compute, sequential outpainting raises the extension KID of the $95$\,M model by $12\,\%$ ($23.1$ \vs $20.6$; $+2.5$ \ci{0.1}{4.7}), and by $19\,\%$ in the windows $1$--$5$ anti-diagonals from the first one, where it first commits content ($+3.9$ \ci{1.2}{6.6}). On VQ tokens, the increase is $22\,\%$. On the final model, it matches our appearance, but its layouts are worse ($+3.1$ \ci{1.9}{4.4} layout KID at $26$m, \cref{fig:supp_sampler_gap}). The combination of both is best.

\paragraph{Samplers}
The \emph{wavefront sampler} is \cref{alg:supp_wavefront}. \emph{Sequential outpainting} processes the windows one at a time in raster order and denoises each to level~$0$ in one pass ($K_0$ steps for the first window, $K$ for every later one); its overlap with finished windows enters as clean context and is never updated, so every cell is final after the first window that covers it. With $K_0=1{,}000$ and $K=128$, both samplers use the same number of network evaluations ($7{,}144$ for a $7\times7$ world). Differences are given as variant minus reference, so positive values favor the reference.

\paragraph{Training and sampler}
\Cref{tab:supp_sampler} completes \cref{tab:ablation} with the fourth cell, \wff training with sequential outpainting. With \wff, neither sampler rises toward far windows ($+1.4$ \ci{-2.2}{4.5} and $-1.0$ \ci{-4.5}{2.3}); without it, both do ($+28.3$ and $+13.2$), and the KID is higher ($+20.6$ \ci{16.7}{24.9} with the wavefront sampler, $+8.2$ \ci{5.1}{11.6} with sequential outpainting). The context shapes do not explain the gain of \wff with sequential outpainting. In exactly the states of sequential outpainting (half or L-shaped clean context at the window border; $112$ held-out windows), the per-token denoising loss of the model trained without \wff equals that of the \wff model within $1\,\%$, at the context border as elsewhere, and differs only on the wavefront maps ($+3.3\,\%$). The combination of \wff and the wavefront sampler has the lowest KID and layout KID of all four cells. Without \wff, the wavefront sampler is worse than sequential outpainting ($+9.8$ \ci{4.9}{14.9}), because the denoiser has never seen its noise-level maps. This is the train--test mismatch that \wff removes.

\paragraph{Final model and representation}
On the final $318$\,M model, both samplers reach the same appearance KID at $14$\,m and $26$\,m ($-1.8$ \ci{-3.7}{0.1} and $-0.7$ \ci{-2.2}{0.7}), but over long rollouts sequential outpainting loses the layout: at $26$\,m, its layout KID is higher by $+3.1$ \ci{1.9}{4.4} and its layout FID by $+3.0$ \ci{1.4}{5.0}. In \cref{fig:supp_sampler_gap}, the difference favors ours at $112$ of the $144$ window positions, significantly at $17$ and against ours at one, and it lies in the interior of the scene ($+3.6$ \ci{2.3}{5.0} over its $113$ interior windows), not at the edges where windows close the lattice. By distance, it is significant from $d=11$ on ($+4.0$ \ci{2.1}{5.9} for $d=11$--$15$, $+4.5$ \ci{2.3}{7.0} for $d=16$--$22$), where each window continues content that was generated many windows earlier.

\section{Representation and Method}
\label{sec:supp_repr}
\label{sec:supp_bounds}
\label{sec:supp_ggpt_tokens}

\begin{table}[t]
\centering
\caption{\textbf{Representation and method.} \kid of single windows (\cref{tab:uncond}) and of $14$\,m extensions, the margin above the reconstruction of each latent space (gray: held-out tiles encoded and decoded), and the stability metrics of \cref{tab:extension}. In both latent spaces, our model is closest to the reconstruction and does not drift. Ours (VQ): our model on the VQ tokens of \ggpt ($91.6$\,M), decoded by its decoder. $^\dagger$On the first $100$ held-out tiles, the encoder and decoder of \wg reach the same KID as ours ($10.4$ \vs $10.3$; \cref{sec:supp_repr}). Worlds: \ggpt 43, all others 100.}
\label{tab:supp_representation}
\vspace{-0.6em}
\scriptsize
\setlength{\tabcolsep}{2.4pt}
\begin{tabular}{@{}llcccccc@{}}
\toprule
& & \multicolumn{2}{c}{Single window} & \multicolumn{4}{c}{Extension, $14$\,m}\\
\cmidrule(lr){3-4}\cmidrule(l){5-8}
Latents & Method & KID & $\Delta$ceil. & KID & $\Delta$ceil. & Drift & Slope\\
\midrule
VQ tokens & \textcolor{gray}{reconstruction} & \textcolor{gray}{43.7} & \textcolor{gray}{--} & & & & \\
          & \ggpt & 50.6 & $+6.9$ & 82.5 & $+38.8$ & 23.6 & 3.14\\
          & Ours (VQ) & 49.4 & $+5.7$ & 55.3 & $+11.6$ & 0.10 & $-0.02$\\
\midrule
Struct.\ lat. & \textcolor{gray}{reconstruction} & \textcolor{gray}{11.8} & \textcolor{gray}{--} & & & & \\
          & \wg & 45.0 & $+33.2^\dagger$ & 46.5 & $+34.7^\dagger$ & 0.67 & 0.11\\
          & Ours & \textbf{13.8} & $\mathbf{+2.1}$ & \textbf{17.7} & $\mathbf{+5.9}$ & 0.11 & $-0.05$\\
\bottomrule
\end{tabular}
\vspace{-0.8em}
\end{table}

SceneRoll differs from \ggpt in the latent representation (TRELLIS structured latents instead of VQ tokens) and in the generator. To separate the two, we train our generator ($91.6$\,M) on the VQ tokens of \ggpt and keep its tokenizer, decoder, and evaluation protocol, and we encode and decode the 447 held-out reference tiles with both autoencoders to measure the reconstruction ceiling of each latent space (\cref{tab:supp_representation}). The VQ reconstruction reaches a KID of $43.7$, the TRELLIS reconstruction $11.8$. Single windows lie $6.9$ above their ceiling for \ggpt, $5.7$ for our model on VQ tokens, and $2.1$ for SceneRoll, so most of the gain of \cref{tab:uncond} over \ggpt comes from the representation.

The extension gains do not follow from the representation. With the same tokens, decoder, and extension protocol, our model reaches an extension KID of $55.3$ \ci{52.7}{57.9}, a drift of $0.10$ \ci{-0.26}{0.57}, and a slope of $-0.02$ \ci{-0.15}{0.15} over 100 worlds, whereas \ggpt reaches $82.5$ \ci{67.4}{103.3}, $23.6$ \ci{9.8}{41.0}, and $3.14$ \ci{0.30}{6.75} over 43 worlds. On $22\times22$\,m lattices, our VQ model fills $84$--$87\,\%$ of the requested floor area (3 worlds), \ggpt $6$--$51\,\%$ (7 worlds). Under the evaluation code and reference set of \ggpt ($1{,}000$ unconditional samples, geometry above $2.4$\,m cut), our VQ model also has the lower appearance FID / KID ($64.7$ / $52.7$ \vs $92.2$ / $80.8$) and layout FID / KID ($76.9$ / $71.1$ \vs $82.2$ / $77.6$). Within the structured latents, training without \wff raises the extension KID of the $95$\,M model by $20.6$ \ci{16.7}{24.9} (\cref{tab:supp_sampler}). \wg generates the same kind of TRELLIS latents: encoded and decoded with its own pipeline ($2\times2$ blocks of $3$\,m, cropped), the first $100$ reference tiles reach the same KID as with ours ($10.4$ \ci{8.7}{12.3} \vs $10.3$ \ci{8.5}{12.3}. Paired $+0.1$ \ci{-1.5}{1.6}), so its gap to our model does not come from the representation.

\subsection{Color-Normalized and DINOv2 KID}
\label{sec:supp_stylekid}
The Inception KID is sensitive to global color, brightness, and contrast, which differ between the decoders of the compared methods. We therefore repeat \cref{tab:uncond} and the 3D-FRONT part of \cref{tab:completion} with color-normalized Inception features (foreground pixels in CIE Lab, each channel standardized per image and mapped to the mean moments of the reference images) and with the CLS token of DINOv2 ViT-L/14 at $224$\,px, with the same samples, references, views, estimator, and bootstrap units (\cref{tab:supp_stylekid_uncond,tab:supp_stylekid_completion}). Color normalization lowers the unconditional KID of every method, most for \wg ($45.0\to33.3$) and least for \ggpt ($50.6\to49.8$). SceneRoll has the lowest value in all columns, with intervals disjoint from those of every baseline. In completion, all paired differences to the baselines exclude zero; the closest baseline, \wg, is behind by $8.3$ \ci{7.0}{9.5} and $4.4$ \ci{3.1}{5.7} in KID$_\text{cn}$ ($25\,\%$ and $50\,\%$) and by $10.1$ \ci{9.2}{11.0} and $7.4$ \ci{6.6}{8.1} in KID$_\text{DINOv2}$.

\begin{table*}[t]
\begin{minipage}[t]{0.525\textwidth}
\centering
\caption{\textbf{Unconditional generation with style-robust features.} Rows of \cref{tab:uncond} with Inception features of color-normalized images (cn) and DINOv2 features; KID and KID$_\text{cn}$ $\times10^3$, KID$_\text{DINOv2}$ $\times10$, second line: 95\,\% interval. Ours has the lowest value in every column.}
\label{tab:supp_stylekid_uncond}
\vspace{-0.6em}
\scriptsize
\setlength{\tabcolsep}{2pt}
\fitto{\linewidth}{%
\begin{tabular}{@{}lccccc@{}}
\toprule
Method & KID$\downarrow$ & KID$_\text{cn}\!\downarrow$ & KID$_\text{DINOv2}\!\downarrow$ & FID$\downarrow$ & FID$_\text{cn}\!\downarrow$\\
\midrule
\wfd~\cite{joshi2026worldflow3d} & 56.8 & 53.6 & 28.7 & 63.9 & 57.6\\
\addlinespace[-0.25em] & \ci{54.9}{58.8} & \ci{51.1}{55.9} & \ci{27.5}{29.7} & \ci{62.4}{65.6} & \ci{55.6}{59.4}\\
\ggpt~\cite{gaussiangpt2026} & 50.6 & 49.8 & 38.7 & 61.0 & 59.7\\
\addlinespace[-0.25em] & \ci{48.8}{52.4} & \ci{47.9}{51.6} & \ci{37.4}{40.2} & \ci{59.2}{62.6} & \ci{57.8}{61.4}\\
\wg~\cite{li2026worldgrow} & 45.0 & 33.3 & 26.7 & 53.6 & 42.2\\
\addlinespace[-0.25em] & \ci{43.3}{47.0} & \ci{31.7}{35.2} & \ci{25.6}{27.8} & \ci{51.8}{55.2} & \ci{40.5}{43.9}\\
\papername (ours) & \best{13.8} & \best{12.4} & \best{7.3} & \best{21.2} & \best{19.9}\\
\addlinespace[-0.25em] & \ci{12.8}{14.9} & \ci{11.4}{13.5} & \ci{6.7}{7.9} & \ci{20.3}{22.3} & \ci{19.0}{20.9}\\
\bottomrule
\end{tabular}}
\end{minipage}\hfill
\begin{minipage}[t]{0.455\textwidth}
\centering
\caption{\textbf{Scene completion with style-robust features.} Rows and 3D-FRONT columns of \cref{tab:completion} with color-normalized Inception (cn, $\times10^3$) and DINOv2 ($\times10$) features; second line: 95\,\% interval over contexts. All paired differences to the baselines exclude zero.}
\label{tab:supp_stylekid_completion}
\vspace{-0.6em}
\scriptsize
\setlength{\tabcolsep}{3pt}
\fitto{\linewidth}{%
\begin{tabular}{@{}lcccc@{}}
\toprule
& \multicolumn{4}{c}{3D-FRONT}\\
\cmidrule(l){2-5}
& \multicolumn{2}{c}{$25\,\%$} & \multicolumn{2}{c}{$50\,\%$}\\
\cmidrule(lr){2-3}\cmidrule(l){4-5}
Method & cn$\downarrow$ & DINOv2$\downarrow$ & cn$\downarrow$ & DINOv2$\downarrow$ \\
\midrule
\wfd~\cite{joshi2026worldflow3d} & 34.7 & 28.0 & 28.8 & 24.1 \\
\addlinespace[-0.25em] & \ci{32.1}{37.3} & \ci{26.6}{29.6} & \ci{26.6}{31.1} & \ci{22.7}{25.6} \\
\ggpt~\cite{gaussiangpt2026} & 48.8 & 33.7 & 47.4 & 32.6 \\
\addlinespace[-0.25em] & \ci{46.9}{51.3} & \ci{32.6}{35.0} & \ci{45.3}{50.0} & \ci{31.5}{34.1} \\
\wg~\cite{li2026worldgrow} & 19.1 & 16.4 & 14.4 & 13.5 \\
\addlinespace[-0.25em] & \ci{18.1}{20.3} & \ci{15.6}{17.4} & \ci{13.5}{15.6} & \ci{12.7}{14.4} \\
\papername (ours) & \best{10.8} & \best{6.3} & \best{9.9} & \best{6.1} \\
\addlinespace[-0.25em] & \ci{9.7}{12.3} & \ci{5.8}{7.1} & \ci{8.8}{11.5} & \ci{5.6}{6.9} \\
\bottomrule
\end{tabular}}
\end{minipage}
\vspace{-0.8em}
\end{table*}

\section{Confidence Intervals}
\label{sec:supp_ci}
\begin{table}[t]
\centering
\caption{\textbf{Unconditional generation with 95\,\% intervals.} Rows of \cref{tab:uncond}, $n=447$ windows per method. Our intervals overlap no baseline interval. Bootstrap unit: windows for \ggpt and ours, worlds for \wfd ($75$) and \wg ($98$), whose windows are cut from shared worlds; KID $2{,}000$ draws, FID $200$ bias-corrected draws.}
\label{tab:supp_ci_uncond}
\vspace{-0.6em}
\scriptsize
\setlength{\tabcolsep}{4pt}
\begin{tabular}{@{}lcc@{}}
\toprule
Method & \kid$\downarrow$ & FID$\downarrow$\\
\midrule
\wfd~\cite{joshi2026worldflow3d} & 56.8 \ci{54.9}{58.8} & 63.9 \ci{62.4}{65.6}\\
\ggpt~\cite{gaussiangpt2026} & 50.6 \ci{48.8}{52.4} & 61.0 \ci{59.2}{62.6}\\
\wg~\cite{li2026worldgrow} & 45.0 \ci{43.3}{47.0} & 53.6 \ci{51.8}{55.2}\\
\papername (ours) & \best{13.8} \ci{12.8}{14.9} & \best{21.2} \ci{20.3}{22.3}\\
\bottomrule
\end{tabular}
\vspace{-0.8em}
\end{table}

\begin{table*}[t]
\begin{minipage}[t]{0.33\textwidth}\vspace{0pt}
\caption{\textbf{Scene completion with 95\,\% intervals.} Rows and columns of \cref{tab:completion}; second line: 95\,\% bootstrap interval over contexts ($2{,}000$ draws, all draws of a context resampled together).}
\label{tab:supp_ci_completion}
\end{minipage}\hfill
\begin{minipage}[t]{0.65\textwidth}\vspace{0pt}
\centering
\scriptsize
\setlength{\tabcolsep}{2.5pt}
\fitto{\linewidth}{%
\begin{tabular}{@{}lcccccc@{}}
\toprule
& \multicolumn{2}{c}{3D-FRONT \kid$\downarrow$} & \multicolumn{4}{c}{ScanNet++}\\
\cmidrule(lr){2-3}\cmidrule(l){4-7}
& & & \multicolumn{2}{c}{LPIPS$\downarrow$} & \multicolumn{2}{c}{\kid$\downarrow$}\\
Method & $25\,\%$ & $50\,\%$ & $25\,\%$ & $50\,\%$ & $25\,\%$ & $50\,\%$\\
\midrule
\wfd~\cite{joshi2026worldflow3d} & 43.9 & 39.5 & 0.141 & 0.118 & 39.7 & \second{25.7}\\
\addlinespace[0em] & \ci{41.3}{46.6} & \ci{36.9}{41.9} & \ci{0.137}{0.144} & \ci{0.114}{0.121} & \ci{36.7}{43.4} & \ci{22.7}{29.8}\\
\ggpt~\cite{gaussiangpt2026} & 44.6 & 42.6 & \second{0.132} & \second{0.112} & \second{32.0} & 29.8\\
\addlinespace[0em] & \ci{43.0}{46.7} & \ci{40.9}{44.8} & \ci{0.127}{0.136} & \ci{0.107}{0.117} & \ci{29.0}{36.1} & \ci{27.0}{34.0}\\
\wg~\cite{li2026worldgrow} & \second{23.1} & \second{17.1} & 0.139 & 0.113 & 33.5 & 28.0\\
\addlinespace[0em] & \ci{22.1}{24.4} & \ci{16.1}{18.4} & \ci{0.135}{0.143} & \ci{0.110}{0.117} & \ci{29.8}{37.8} & \ci{24.8}{32.3}\\
\papername (ours) & \best{12.2} & \best{11.4} & \best{0.123} & \best{0.103} & \best{31.8} & \best{24.2}\\
\addlinespace[0em] & \ci{11.1}{13.8} & \ci{10.3}{13.0} & \ci{0.119}{0.127} & \ci{0.100}{0.106} & \ci{28.3}{36.2} & \ci{21.1}{28.9}\\
\bottomrule
\end{tabular}}
\end{minipage}
\vspace{-0.8em}
\end{table*}

\begin{table*}[t]
\centering
\caption{\textbf{Scene extension with 95\,\% intervals.} Rows and columns of \cref{tab:extension}; second line: 95\,\% bootstrap interval over scenes (number of scenes in parentheses). In all quality columns, our values are lower than those of both baselines, with non-overlapping intervals. KID and drift $\times10^3$, DINOv2 KID and drift $\times10$.}
\label{tab:supp_ci_extension}
\vspace{-0.6em}
\scriptsize
\setlength{\tabcolsep}{1.8pt}
\fitto{\textwidth}{%
\begin{tabular}{@{}lcccccccccc@{}}
\toprule
& \multicolumn{5}{c}{Quality (average over all windows)} & \multicolumn{5}{c}{Stability}\\
\cmidrule(lr){2-6}\cmidrule(l){7-11}
& \multicolumn{3}{c}{Appearance} & \multicolumn{2}{c}{Layout} & \multicolumn{3}{c}{Drift$\downarrow$} & & \\
\cmidrule(lr){2-4}\cmidrule(lr){5-6}\cmidrule(lr){7-9}
Method & \kid$\downarrow$ & FID$\downarrow$ & \stk{KID$_\text{DINOv2}$}{${\times}10\!\downarrow$} & \kid$\downarrow$ & FID$\downarrow$ & Incep. & DINOv2 & color-n. & Slope$\downarrow$ & \stk{Near/far}{acc.$\downarrow$}\\
\midrule
\multicolumn{11}{@{}l}{\emph{$6\times6$ windows, $14$\,m}}\\
\ggpt~\cite{gaussiangpt2026} & 82.5 & 99.7 & 73.1 & 77.9 & 113.9 & 23.6 & 31.1 & 26.2 & 3.14 & 0.67\\
\addlinespace[-0.25em] & \ci{67.4}{103.3} & \ci{87.9}{113.9} & \ci{57.5}{94.9} & \ci{64.7}{97.1} & \ci{104.3}{125.8} & \ci{9.8}{41.0} & \ci{13.2}{52.5} & \ci{11.0}{45.9} & \ci{0.30}{6.75} & \ci{0.62}{0.73}\\
\wg~\cite{li2026worldgrow} & 46.5 & 51.9 & 28.4 & 59.7 & 69.4 & 0.67 & 0.27 & 0.56 & 0.11 & 0.68\\
\addlinespace[-0.25em] & \ci{45.3}{47.6} & \ci{51.1}{52.7} & \ci{27.3}{29.3} & \ci{57.0}{62.8} & \ci{67.4}{71.2} & \ci{0.24}{1.21} & \ci{0.03}{0.57} & \ci{0.16}{0.99} & \ci{-0.04}{0.29} & \ci{0.64}{0.72}\\
\papername & \best{17.7} & \best{22.3} & \best{9.6} & \best{37.7} & \best{57.9} & \best{0.11} & \best{0.06} & \best{0.11} & $\mathbf{-0.05}$ & \best{0.58}\\
\addlinespace[-0.25em] & \ci{16.2}{19.0} & \ci{21.1}{23.5} & \ci{8.8}{10.4} & \ci{36.0}{39.4} & \ci{56.5}{59.3} & \ci{-0.21}{0.62} & \ci{-0.14}{0.40} & \ci{-0.20}{0.53} & \ci{-0.20}{0.12} & \ci{0.54}{0.62}\\
\midrule
\multicolumn{11}{@{}l}{\emph{$12\times12$ windows, $26$\,m}}\\
\wg~\cite{li2026worldgrow} & 43.2 & 48.8 & 27.1 & 56.6 & 67.7 & 2.83 & 1.21 & 1.87 & 0.17 & 0.80\\
\addlinespace[-0.25em] & \ci{42.0}{44.6} & \ci{47.7}{50.1} & \ci{25.9}{28.3} & \ci{53.5}{59.5} & \ci{65.9}{69.7} & \ci{0.96}{4.98} & \ci{0.34}{2.24} & \ci{0.55}{3.54} & \ci{0.01}{0.34} & \ci{0.76}{0.84}\\
\papername & \best{18.7} & \best{23.2} & \best{10.0} & \best{35.2} & \best{56.4} & \best{0.39} & \best{0.24} & \best{0.36} & \best{0.00} & \best{0.65}\\
\addlinespace[-0.25em] & \ci{17.7}{19.8} & \ci{22.3}{24.1} & \ci{9.5}{10.5} & \ci{34.4}{36.0} & \ci{55.5}{57.5} & \ci{-0.20}{1.19} & \ci{-0.10}{0.73} & \ci{-0.21}{1.16} & \ci{-0.06}{0.07} & \ci{0.61}{0.69}\\
\bottomrule
\end{tabular}}
\vspace{-0.8em}
\end{table*}

\Cref{tab:supp_ci_uncond,tab:supp_ci_completion,tab:supp_ci_extension} repeat \cref{tab:uncond,tab:completion,tab:extension} with 95\,\% intervals. All intervals are percentile bootstrap intervals with the generated samples resampled and the reference held fixed. The unit is the independent sample: a window for unconditional generation (a world for \wfd and \wg, whose windows are cut from shared worlds), a context with all its draws for completion, and a scene for extension. We use $2{,}000$ draws for KID, LPIPS and the near/far accuracy, $1{,}000$ for the extension KID, drift and slope (the slope is refit in every draw), and $200$ for FID, whose interval is shifted by the bootstrap bias estimate. Differences are paired, with both terms on the same resample, where the samples correspond (ScanNet++ contexts), and resampled independently otherwise.

\paragraph{Unconditional Generation and Completion}
Our unconditional KID and FID and our 3D-FRONT completion KID (both fractions) are lower than those of every baseline, with non-overlapping intervals. On ScanNet++, the paired LPIPS difference (baseline $-$ ours) excludes zero against every baseline at both fractions. The paired KID difference excludes zero against \wfd at $25\,\%$ ($+8.0$ \ci{3.0}{12.5}) and against \ggpt ($+5.5$ \ci{0.8}{10.3}) and \wg ($+3.8$ \ci{0.7}{6.9}) at $50\,\%$, and contains zero against \ggpt ($+0.3$ \ci{-4.5}{5.1}) and \wg ($+1.7$ \ci{-2.2}{5.4}) at $25\,\%$ and against \wfd ($+1.5$ \ci{-3.0}{5.5}) at $50\,\%$.

\paragraph{Extension}
In all five quality columns, the intervals of our method do not overlap those of either baseline at both scene sizes. Against \ggpt, the Inception drift is higher by $23.5$ \ci{9.7}{41.0} and the slope by $3.19$ \ci{0.34}{6.73}. Against \wg at $14$\,m, the differences in the three drifts and the slope contain zero. At $26$\,m, its Inception drift is higher by $2.4$ \ci{0.5}{4.7} and rises from $0.74$ \ci{-0.32}{2.14} at $d=3$--$5$ to $2.83$ \ci{0.96}{4.98} at $d=16$--$22$ (slope $0.17$ \ci{0.01}{0.34}); ours stays between $0.34$ and $0.64$ (slope $0.00$ \ci{-0.06}{0.07}). Our near/far accuracy is the lowest. In permutation tests that pool the worlds of two methods and refit both pipelines ($1{,}000$ permutations), the one-sided $p$-values are $0.003$ against \wg at $14$\,m, $0.012$ against \ggpt (two-sided $0.068$), and $\leq0.001$ against \wg at $26$\,m. For reference, $47$ real held-out houses score $0.75$ \ci{0.70}{0.79} under the same protocol, so real layouts do not score $0.5$ on this test.

\section{Near-Duplicates and Memorization}
\label{sec:supp_dedup}
\label{sec:supp_memo}

3D-FRONT reuses room layouts across houses, so some held-out windows have a geometric near-duplicate among the training houses. For each window, we search all 4{,}025 training houses by voxel IoU over every $25$\,cm shift and the eight rotations and reflections, followed by the Chamfer distance (CD) between occupied voxel centers at the best alignment.

\paragraph{De-duplicated evaluation}
With rules fixed before any score was computed, 32 of the 447 reference windows are \emph{exact} duplicates (voxel IoU $\geq0.999$ or CD $\leq0.01$\,cm) and 84 \emph{near}-duplicates (CD $<2$\,cm, including the exact ones); completion contexts and reference inherit these labels. \Cref{tab:supp_deduplication} repeats \cref{tab:uncond} and the 3D-FRONT part of \cref{tab:completion} without them. Removing exact duplicates changes no KID by more than $0.7$. Removing near-duplicates raises the unconditional KID of every method slightly (by $0.9$ for ours, $1.2$ for \wg, $1.6$ for \ggpt, $0.3$ for \wfd), while removing the same number of random windows changes none by more than $0.2$.

\begin{table}[t]
\centering
\caption{\textbf{Evaluation without near-duplicate held-out windows.} \kid of \cref{tab:uncond} and of the 3D-FRONT completion of \cref{tab:completion} with the full reference, without exact geometric duplicates of training windows (voxel IoU $\geq0.999$ or CD $\leq0.01$\,cm), and without every window within $2$\,cm CD of a training window. The ranking is unchanged under every rule.}
\label{tab:supp_deduplication}
\vspace{-0.6em}
\scriptsize
\setlength{\tabcolsep}{3pt}
\begin{tabular}{@{}lccc@{}}
\toprule
& Full & Exact duplicates removed & CD $<2$\,cm removed\\
\midrule
\multicolumn{4}{@{}l}{\emph{Unconditional, reference windows}} \\
& 447 & 415 & 363\\
\wfd & 56.8 & 57.4 & 57.0\\
\ggpt & 50.6 & 50.7 & 52.2\\
\wg & 45.0 & 45.2 & 46.2\\
Ours & \textbf{13.8} & \textbf{13.8} \ci{12.8}{14.9} & \textbf{14.7} \ci{13.6}{15.9}\\
\midrule
\multicolumn{4}{@{}l}{\emph{Completion, $25\,\%$ / $50\,\%$ known, contexts / reference windows}} \\
& 200 / 247 & 188 / 227 & 163 / 200\\
\wfd & 43.9 / 39.5 & 44.2 / 39.7 & 44.3 / 40.5\\
\ggpt & 44.6 / 42.6 & 44.7 / 42.6 & 46.0 / 44.1\\
\wg & 23.1 / 17.1 & 23.6 / 17.5 & 24.8 / 18.4\\
Ours & \textbf{12.2} / \textbf{11.4} & \textbf{12.4} / \textbf{11.6} & \textbf{13.0} / \textbf{11.9}\\
\bottomrule
\end{tabular}
\vspace{-0.8em}
\end{table}

\begin{figure}[t]
  \centering
\includegraphics[width=\linewidth]{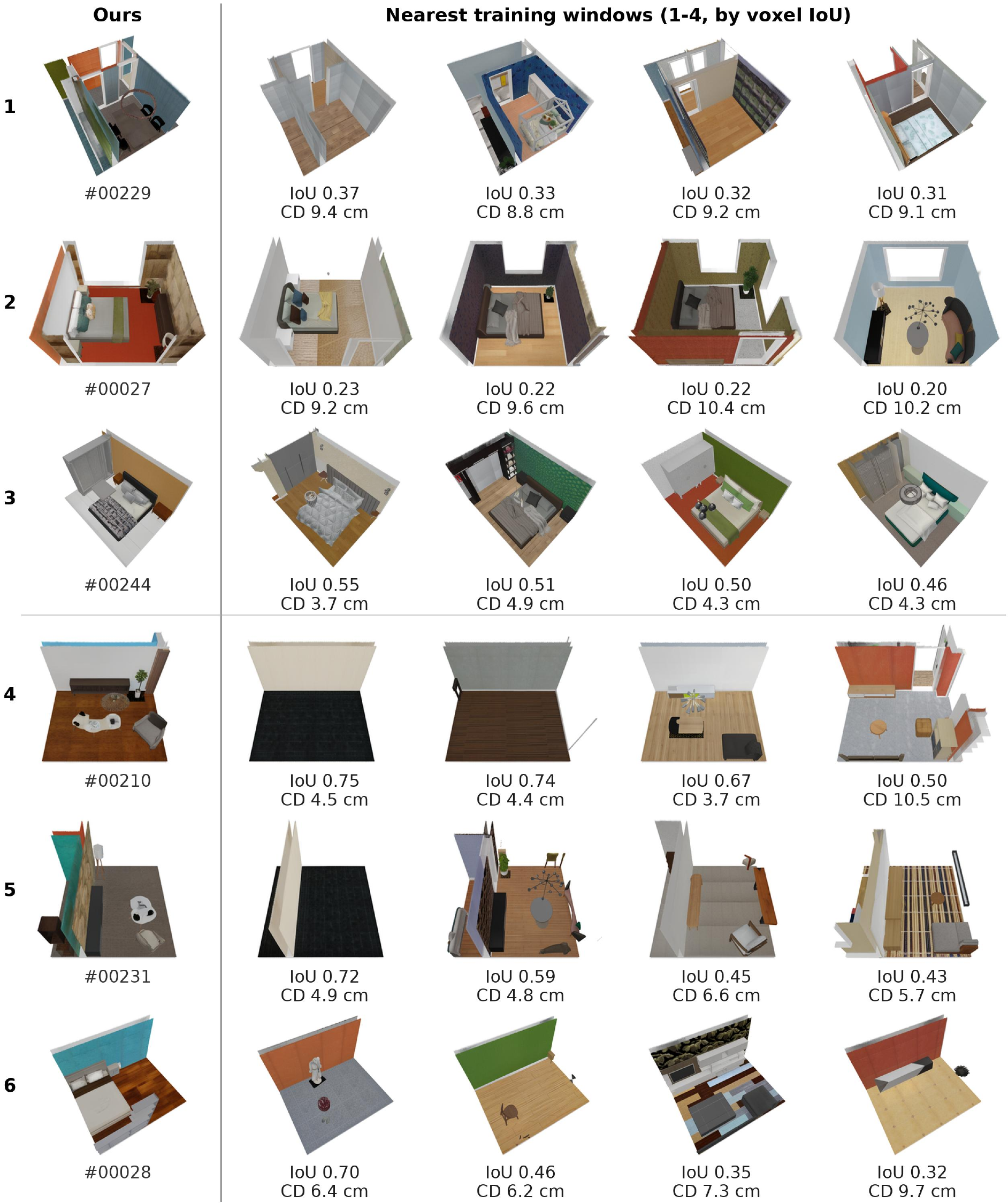}
  \vspace{-0.6em}
  \caption{\textbf{Nearest training windows.} Unconditional samples of the final model (left) and their four nearest training tiles by voxel IoU (right; labels: voxel IoU and Chamfer distance). Rows 1--3 are random samples, rows 4--6 the three samples closest to any training tile. Room footprints can be similar, but furniture and materials differ.}
  \label{fig:supp_nearest}
\end{figure}

\paragraph{Memorization}
For the 447 unconditional samples of \cref{tab:uncond}, we shortlist the eight closest training houses by token-level occupancy IoU against all $50{,}927$ training tiles under the eight rotations and reflections, and compare their tiles at full resolution. No sample lies closer than $3.6$\,cm in CD to a training tile (median $8.3$\,cm), and none reaches a voxel IoU of $0.8$, whereas $436$ held-out real tiles (one per house with a tile at least $20\,\%$ occupied) have a median of $6.8$\,cm and $23\,\%$ lie below $2$\,cm. Against TRELLIS reconstructions of training and of held-out tiles as references, the KID of our samples is $4.0$ \ci{3.2}{4.8} and $4.2$ \ci{3.4}{5.2}, so our samples are not measurably closer to the training tiles than to held-out tiles (both KIDs are low because the references pass through the same decoder). \Cref{fig:supp_nearest} shows nearest neighbors.

\section{Evaluation Protocol and Baselines}
\label{sec:supp_protocol}

\paragraph{Baselines}
\Cref{tab:supp_baselines} lists the checkpoint, size, training data, and sampler of every baseline. Our 447 held-out houses are the validation split of \ggpt; the \wg and \wfd releases contain no list of training houses, so their overlap with these houses cannot be determined. For completion with \wfd, we use the sequential branch of its released code, which samples chunks one after another and replaces everything already generated by its known values before every Euler step; we order the chunks by their distance from the context, write the context back after each chunk, and skip chunks inside the context. Its chunks are $5.63\times2.11\times5.63$\,m at the coarse level with an overlap of one half.

\begin{table*}[t]
\centering
\caption{\textbf{Baseline settings.} Released checkpoints, parameters of the generative networks (decoders and tokenizers excluded unless stated), training data, samplers, and the source of the unconditional windows of \cref{tab:uncond}. All baselines run with the authors' code; changes are listed in the text.}
\label{tab:supp_baselines}
\vspace{-0.6em}
\scriptsize
\setlength{\tabcolsep}{3pt}
\begin{tabular}{@{}lL{2.6cm}L{2.4cm}L{2.9cm}L{3.4cm}L{3.6cm}@{}}
\toprule
Method & Checkpoint & Parameters & Training houses & Sampler & Unconditional windows (\cref{tab:uncond})\\
\midrule
\ggpt & released 3D-FRONT model and VQ tokenizer & $326.9$\,M & its training split; our 447 held-out houses are its validation split & autoregressive, temperature $0.9$, top-$p$ $0.9$; single windows with the authors' chunk sampler; extension worlds with the authors' scene rollout and its default of up to 5 retries of empty columns & 447 sampled windows; of two sample sets of the same settings, \cref{tab:uncond} uses the one with the lower KID, $50.6$ against $52.9$\\
\wg & released models & $980.7$\,M (coarse) $+\,980.7$\,M (fine) $+\,1{,}073.4$\,M (latents) $+\,85.4$\,M (decoder) & 3{,}072 filtered and 353 corrected 3D-FRONT houses, no held-out list released & three flow stages with 50 Euler steps each, fine stage as SDEdit with strength $0.3$, no guidance & 447 of the $3{,}600$ windows of the $6\times6$-window lattices of 100 worlds, drawn at random; they fall into 98 of the 100 worlds\\
\wfd & released 3D-FRONT cascade & $672.2$\,M (coarse) $+\,672.2$\,M (color) & 3D-FRONT, no list released & $25+25$ Euler steps, no guidance; joint mode; sequential branch for completion & 447 of the $3\times2$ crops of 75 joint scenes of $14.08\times8.45$\,m\\
\midrule
Ours & \cref{tab:supp_hyperparameters} & $317.9$\,M & GaussianGPT training split & \cref{alg:supp_wavefront} & 447 independent windows, 1{,}000 steps\\
\bottomrule
\end{tabular}
\vspace{-0.8em}
\end{table*}

\paragraph{Completion contexts}
Each method receives the context in its own representation. Ours is the encoded structured latent of the known tokens. Encoding a context that ends exactly at the cut makes the open cut part of the image features, and the model then closes objects at the cut. We therefore render the known part together with a one-token ($0.25$\,m) margin for the encoder and drop the margin tokens in latent space, so they are regenerated with the withheld region. \wg uses the same encoder and receives its context in the same way, encoded with its own $3$\,m block boxes and completed by its block inpainting with fixed context. \ggpt receives the known part as its VQ tokens and, following the authors' convention, the number of tokens of the withheld region. For \wfd, the context is converted to its distance field and color volume by TSDF fusion of 48 orbit and 64 interior renders of the context Gaussians at $1.1$\,cm. The contexts are the windows of the first 200 held-out houses, and the completion reference consists of the windows of the remaining 247, so they never share a house.

\paragraph{Rendering}
The Gaussians of SceneRoll, \ggpt, and \wg are rendered with gsplat from their own colors; the vertex-colored mesh of \wfd is rendered with the mesh renderer, cameras, and shading of the reference. The floors of \wg and \wfd are moved to the floor height of the reference windows. No method receives an exposure correction. All runtimes of Sec.~\ref{sec:exp_rollout} were measured on NVIDIA A100 GPUs, not on the GH200 nodes used for training.

\paragraph{Data}
3D-FRONT tiles ($4$\,m, ceilings and light bands removed, vertical extent $[-0.2,3.8]$\,m) are clipped from the meshes, rendered from 150 views, and encoded by averaging the DINOv2 features of the views on the $64^3$ voxels and applying the TRELLIS encoder with the posterior mean. For ScanNet++, we process the SceneSplat fits of all 956 scenes in the order of the SHA-1 hash of their IDs: the floor is fitted to flat Gaussians and moved to the floor height of the 3D-FRONT tiles, scenes tilted by more than $2^\circ$ are rejected, and the walls are aligned with the axes. A scene is kept if its fit has a validation PSNR of at least $28$\,dB, a footprint of at least $8$\,m$^2$, and a height of at least $2.2$\,m, and if its $4$\,m window with the largest footprint is covered to at least $50\,\%$ and its withheld part to at least $30\,\%$ for every mask. The first 200 such scenes are contexts, the next 300 the KID reference. The ceiling is removed $0.1$\,m below its detected height before encoding.

\paragraph{Metrics}
Each window is rendered from 10 orbit views around its center ($20^\circ$ elevation, $6$\,m radius, $90^\circ$ field of view, $256^2$\,px, white background), with geometry above $2.4$\,m removed in all methods and in the reference. The reference consists of one held-out window per house (447), clipped from the 3D-FRONT meshes and shaded as albedo $\times(0.5+0.4\,|\mathbf n\cdot\mathbf l|)$. KID and FID use the Inception-v3 pool features of torch-fidelity; KID is the unbiased squared MMD with kernel $(\mathbf a^\top\mathbf b/2048+1)^3$, where one item is a window with its 10 views. The layout KID applies the same estimator to a top-down render of the depth of the lowest $2.4$\,m. In extension, we score the $6\times6$ ($12\times12$) windows nearest to the first window of a $7\times7$ ($13\times13$) rollout; $d=i+j$ is the distance of window $(i,j)$ from the first one. The extension KID averages the KID over window positions. The drift is the squared MMD between a far window ($d\geq6$ at $14$\,m, $16\le d\le22$ at $26$\,m) and the near windows of the same type (corner, edge, or interior), averaged over the far windows; the slope is the least-squares slope of the drift over $d$. The near/far accuracy is the out-of-fold accuracy of a logistic regression that separates $5$ near from $5$ far windows of each world by their Inception features (5-fold cross-validation by world). On ScanNet++, LPIPS compares renders of the withheld region only. For the structure statistics of \cref{sec:exp_rollout}, a window is \emph{empty} if none of its voxels is occupied. Open spaces are computed on a $0.2$\,m grid of the occupancy: a column is wall if it is occupied between $2.0$ and $2.4$\,m and floor if it is occupied below $0.6$\,m; floor columns without wall form the room area, and its 4-connected components are the rooms. A room is an open space if its area exceeds $45.6$\,m$^2$, the 99th percentile of the enclosed rooms of the 447 held-out houses, and the statistic is the share of room area in open spaces.

\section{Implementation Details}
\label{sec:supp_impl}

\Cref{tab:supp_hyperparameters} lists all training and sampling hyperparameters. Below, we describe the token layout, the training states of \wff, and the sampler.

\subsection{Tokens, Window Offsets, and Tile Phase}
\label{sec:supp_packing}
\begin{figure}[t]
\centering
\begin{tikzpicture}[x=0.1cm,y=0.1cm,font=\footnotesize]
  \begin{scope}[shift={(-30,6)}]
    \foreach \i in {0,...,4} {\draw[gray!70] (\i*3,0) -- (\i*3,12); \draw[gray!70] (0,\i*3) -- (12,\i*3);}
    \draw[thick] (0,0) rectangle (12,12);
    \draw[thick] (0,12) -- (4,16) -- (16,16) -- (16,4) -- (12,0);
    \draw[thick] (12,12) -- (16,16);
    \foreach \i in {1,2,3} {\draw[gray!70] (\i*3,12) -- (\i*3+4,16); \draw[gray!70] (12,\i*3) -- (16,\i*3+4);}
    \foreach \k in {1,2,3} {\draw[gray!70] (\k,12+\k) -- (12+\k,12+\k); \draw[gray!70] (12+\k,\k) -- (12+\k,12+\k);}
    \node[below] at (6,-1) {$4^3$ voxels $\times$ 9 ch.};
    \node[below] at (6,-5) {$\to$ 1 token (576)};
    \node[above] at (8,17) {(a) token};
  \end{scope}
  \begin{scope}
    \foreach \i in {0,...,32} {\draw[gray!25,line width=0.2pt] (\i,0) -- (\i,32); \draw[gray!25,line width=0.2pt] (0,\i) -- (32,\i);}
    \draw[black,line width=1.1pt] (0,0) rectangle (32,32);
    \draw[black,line width=1.1pt] (16,0) -- (16,32); \draw[black,line width=1.1pt] (0,16) -- (32,16);
    \draw[blue!80!black,line width=1.0pt] (0.4,0.4) rectangle (15.6,15.6);
    \draw[orange!90!black,line width=1.0pt,dashed] (8.4,0.9) rectangle (23.6,15.1);
    \draw[green!50!black,line width=1.0pt,dash dot] (8.9,8.9) rectangle (23.1,23.1);
    \node[blue!80!black,anchor=south west,inner sep=1pt] at (0.6,0.6) {$(0,0)$};
    \node[orange!90!black,anchor=south east,inner sep=1pt] at (23.4,1.1) {$(8,0)$};
    \node[green!50!black,anchor=north east,inner sep=1pt] at (22.9,22.9) {$(8,8)$};
    \node[above] at (16,33) {(b) tiles and windows, top view};
    \draw[|<->|] (0,-2) -- (16,-2) node[midway,below] {tile: 16 tokens, 4\,m};
    \draw[|<->|] (34,0) -- (34,8) node[midway,right,align=left] {8 tokens\\2\,m};
  \end{scope}
\end{tikzpicture}
\vspace{-0.4em}
\caption{\textbf{Token packing and tile phase.} (a) A block of $4^3$ voxels with nine channels forms one token. (b) Top view of $2\times2$ tiles (thick lines) and their token columns (thin lines). Windows (colored) have the size of a tile and are offset by $8$ tokens; the label of each window is its offset $(o_x,o_y)$ to the tile grid, which sets its tile phase $\boldsymbol\phi$.}
\label{fig:supp_packing}
\vspace{-0.8em}
\end{figure}
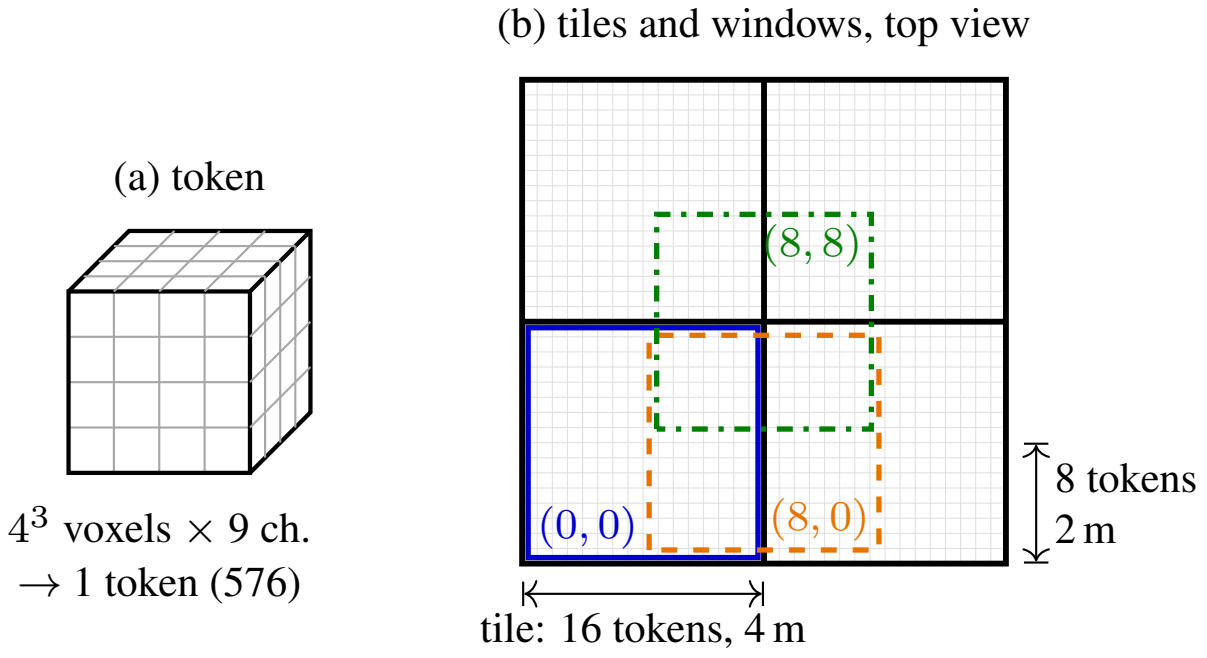

A window is a dense grid of $64^3$ voxels of $6.25$\,cm ($4$\,m, the full height of a tile). Each voxel stores the eight TRELLIS latent channels, normalized with the per-channel statistics of TRELLIS and zero in empty voxels, and the occupancy ($\pm1$); thresholding the occupancy at zero recovers the sparse structured latents of the TRELLIS decoder. Blocks of $4^3$ voxels are flattened, in the order (voxel $x$, $y$, $z$, channel), into $16^3=4{,}096$ tokens of $576$ values, ordered row-major over $(X,Y,Z)$ (\cref{fig:supp_packing}a). The network input of a token concatenates its $576$ noisy values, the $576$ values of the self-conditioning estimate $\mathbf h$, and the $64$ noise levels of its voxels, which are equal since every noise-level map assigns one level per token. Neighboring windows are offset by $32$ voxels ($8$ tokens, $2$\,m), and window $(i,j)$ starts at voxel $(32i,32j,0)$, so a $7\times7$ lattice covers $256\times256\times64$ voxels ($16\times16\times4$\,m). A lattice \emph{cell} is the $2\times2$\,m column of $8\times8\times16$ tokens shared by up to four windows. Attention is full over the $4{,}096$ tokens of a window, with 3D rotary embeddings on window coordinates. Outside the transformer blocks, the denoiser has two zero-initialized residual $3^3$ depthwise convolutions on the token grid ($28$ parameters per channel), after the input projection and before the output layer.

\paragraph{Tile Phase}
Every $4$\,m tile of the canvas is encoded and decoded separately by TRELLIS, and windows with odd $i$ or $j$ straddle two or four tiles. We therefore decode per tile and give each token its tile phase $\boldsymbol\phi=\big((X+o_x)\bmod16,\,(Y+o_y)\bmod16,\,Z\big)$, where $o_x=8\,(i\bmod2)$ and $o_y=8\,(j\bmod2)$ is the offset of window $(i,j)$ to the tile grid in tokens (\cref{fig:supp_packing}b). The phase indexes a learned position embedding added to the token features. Training windows are cropped at a token offset of $0$ or $8$ along each horizontal axis, drawn independently, so all four phase patterns of the sampler occur.

\begin{table}[t]
\centering
\caption{\textbf{Hyperparameters} of the full model ($318$\,M) and of the ablation model ($95$\,M), which differ only in the marked rows ($^\ast$).}
\label{tab:supp_hyperparameters}
\vspace{-0.6em}
\scriptsize
\setlength{\tabcolsep}{3pt}
\begin{tabular}{@{}lL{4.6cm}@{}}
\toprule
\multicolumn{2}{@{}l}{\emph{Canvas and tokens}}\\
Window & $64^3$ voxels of $6.25$\,cm ($4$\,m), stride 32 voxels ($2$\,m)\\
Channels & 8 TRELLIS latents (0 in empty voxels) $+$ occupancy $\pm1$\\
Tokens & $4^3$ voxels each, $16^3=4{,}096$ per window, 576 dims\\
Token input & $576+576+64=1{,}216$ (noisy, self-cond., levels)\\
Clip of $\xhat$ & $|x|\le8$ on latents, $[-1,1]$ on occupancy\\
\midrule
\multicolumn{2}{@{}l}{\emph{Denoiser}}\\
Blocks / width / heads$^\ast$ & 24 / 1{,}024 / 16 ($318$\,M); 12 / 768 / 12 ($95$\,M)\\
Parameters$^\ast$ & $317.9$\,M; $95.1$\,M\\
Attention & full, 3D rotary embeddings, head dim.\ 64\\
Level conditioning & adaLN-single, level embedding of 256 dims\\
Other inputs & tile phase $\boldsymbol\phi$ (learned embedding), self-cond.\ $\mathbf h$\\
Local mixing & two residual $3^3$ depthwise convolutions\\

\midrule
\multicolumn{2}{@{}l}{\emph{Diffusion}}\\
Schedule & cosine, $T=1{,}000$, time shift $s=2$\\
Target & velocity, uniform weight over levels\\
Self-conditioning & first pass with $\mathbf h=0$ in $50\,\%$ of steps\\
Min.\ level & $10^{-3}$ on moving cells\\
\midrule
\multicolumn{2}{@{}l}{\emph{Training mixture} (\cref{sec:supp_training_states})}\\
$w_{\mathrm{ind}},w_{\mathrm{sh}},w_{\mathrm{wave}},w_{\mathrm{comp}}$ & $\frac13,\frac16,\frac14,\frac14$\\
Wavefront geometries & $1\times20$, $20\times1$, $6\times6$ with $\frac14,\frac14,\frac12$; mirrored in $x$, $y$\\
Completion masks & slab, box, half ($x$ / $y$), quarter, L-shape\\
\midrule
\multicolumn{2}{@{}l}{\emph{Optimization}}\\
Optimizer & Muon (hidden matrices, lr $0.02$), AdamW (rest, lr $10^{-4}$, $\beta=(0.9,0.99)$, weight decay $0.01$)\\
LR schedule$^\ast$ & $5\,\%$ warm-up, cosine to $0.1\times$ at 100k, constant to 110k, linear to $0.02\times$ at 120k ($318$\,M); evaluated at 85k ($95$\,M)\\
Batch & 32 windows ($4\times8$)\\
Precision / clipping & bfloat16 / gradient norm $1.0$\\
EMA & $0.999$, EMA weights evaluated\\
Hardware & 4 NVIDIA GH200, $47$\,h ($318$\,M)\\
\midrule
\multicolumn{2}{@{}l}{\emph{Sampling} (\cref{alg:supp_wavefront})}\\
Update & stochastic DDIM, $\eta=1$, $\ephat$ from the clipped $\xhat$\\
Steps & $K_0=1{,}000$ (first window, single windows), $K=128$ (later anti-diagonals)\\
Averaging & uniform over windows of one anti-diagonal (\cref{eq:avg})\\
Batching & up to 8 windows of an anti-diagonal per network call\\
\bottomrule
\end{tabular}
\vspace{-0.8em}
\end{table}

\subsection{Training States of \wff}
\label{sec:supp_training_states}
Each training window receives one noise-level map from \cref{eq:mix}, with weights $w_{\mathrm{ind}}=\frac13$, $w_{\mathrm{sh}}=\frac16$, $w_{\mathrm{wave}}=\frac14$, and $w_{\mathrm{comp}}=\frac14$; independent and shared levels are drawn uniformly from $[0,1]$. A completion map selects the known tokens with one of six masks with equal probability (a prefix of $5$ to $95\,\%$ of the token sequence, a box with $\frac14$ to $\frac12$ of the window extent per axis, a half along $x$ or $y$, a quarter, or an L-shape, with the cuts of the last four in the central half of the window); the known tokens are clean and all others share one level drawn uniformly from $[0,1]$.

For the wavefront maps, we replay the level schedule of the sampler (\cref{eq:coverage}) without the network on a strip of $1\times20$ windows, a strip of $20\times1$ windows, and a lattice of $6\times6$ windows, drawn with probabilities $\frac14$, $\frac14$, and $\frac12$, with every window of a geometry equally likely. For every window $\win_{ij}$ with $d=i+j$, the start and stop levels of its four cells are $1-n_c(d-1)/N_c$ and $1-n_c(d)/N_c$, where $n_c(d)$ counts the anti-diagonals up to $d$ that cover cell $c$. Merging windows with identical start and stop maps yields the 15 states of \cref{tab:supp_states}, each with probability $\sum_g w_g\,m_g/|g|$ ($m_g$: its windows in geometry $g$, $|g|$: windows of $g$). Strips of 40 windows and lattices of $7\times7$, $12\times12$, $13\times13$, and $20\times20$ windows add no state, since every window of a larger lattice is an interior, edge, or corner window of one of the listed kinds. For a drawn state, we sample the progress $\tau$ uniformly from $[0,1]$, set the levels by \cref{eq:coupled} with a minimum of $10^{-3}$ on moving cells, and mirror the map along $x$ and $y$, each with probability $\frac12$.

\newcommand{\stl}[2]{$#1{\to}#2$}
\begin{table}[t]
\centering
\caption{\textbf{Wavefront training states.} The 15 start$\to$stop level pairs of the wavefront maps with their probability $p$, for the four cells of a window: the cell closest to the first window (near), its neighbors along $x$ and $y$, and the opposite cell (far). Level $\ell$ corresponds to timestep $\lceil1000\,\ell\rceil$; strips of $1\times20$ windows extend along $y$, strips of $20\times1$ along $x$.}
\label{tab:supp_states}
\vspace{-0.6em}
\scriptsize
\setlength{\tabcolsep}{2.5pt}
\renewcommand{\arraystretch}{1.1}
\renewcommand{\frac}[2]{#1/#2}
\begin{tabular}{@{}llccccc@{}}
\toprule
Window & Lattice & $p$ & near & $x$-side & $y$-side & far\\
\midrule
interior      & $1\times20$ & $\frac{9}{40}$ & \stl{\frac12}{0} & \stl{\frac12}{0} & \stl{1}{\frac12} & \stl{1}{\frac12}\\
first window  & $1\times20$ & $\frac{1}{80}$ & \stl{1}{0} & \stl{1}{0} & \stl{1}{\frac12} & \stl{1}{\frac12}\\
last window   & $1\times20$ & $\frac{1}{80}$ & \stl{\frac12}{0} & \stl{\frac12}{0} & \stl{1}{0} & \stl{1}{0}\\
\midrule
interior      & $20\times1$ & $\frac{9}{40}$ & \stl{\frac12}{0} & \stl{1}{\frac12} & \stl{\frac12}{0} & \stl{1}{\frac12}\\
first window  & $20\times1$ & $\frac{1}{80}$ & \stl{1}{0} & \stl{1}{\frac12} & \stl{1}{0} & \stl{1}{\frac12}\\
last window   & $20\times1$ & $\frac{1}{80}$ & \stl{\frac12}{0} & \stl{1}{0} & \stl{\frac12}{0} & \stl{1}{0}\\
\midrule
interior            & $6\times6$ & $\frac{2}{9}$ & \stl{\frac13}{0} & \stl{\frac23}{\frac13} & \stl{\frac23}{\frac13} & \stl{1}{\frac23}\\
first column        & $6\times6$ & $\frac{1}{18}$ & \stl{\frac12}{0} & \stl{\frac23}{\frac13} & \stl{1}{\frac12} & \stl{1}{\frac23}\\
first row           & $6\times6$ & $\frac{1}{18}$ & \stl{\frac12}{0} & \stl{1}{\frac12} & \stl{\frac23}{\frac13} & \stl{1}{\frac23}\\
last column         & $6\times6$ & $\frac{1}{18}$ & \stl{\frac13}{0} & \stl{\frac12}{0} & \stl{\frac23}{\frac13} & \stl{1}{\frac12}\\
last row            & $6\times6$ & $\frac{1}{18}$ & \stl{\frac13}{0} & \stl{\frac23}{\frac13} & \stl{\frac12}{0} & \stl{1}{\frac12}\\
end of first column & $6\times6$ & $\frac{1}{72}$ & \stl{\frac12}{0} & \stl{\frac23}{\frac13} & \stl{1}{0} & \stl{1}{\frac12}\\
end of first row    & $6\times6$ & $\frac{1}{72}$ & \stl{\frac12}{0} & \stl{1}{0} & \stl{\frac23}{\frac13} & \stl{1}{\frac12}\\
first window        & $6\times6$ & $\frac{1}{72}$ & \stl{1}{0} & \stl{1}{\frac12} & \stl{1}{\frac12} & \stl{1}{\frac23}\\
last window         & $6\times6$ & $\frac{1}{72}$ & \stl{\frac13}{0} & \stl{\frac12}{0} & \stl{\frac12}{0} & \stl{1}{0}\\
\bottomrule
\end{tabular}
\vspace{-0.8em}
\end{table}

\subsection{Wavefront Sampler}
\label{sec:supp_pseudo}
\Cref{alg:supp_wavefront} gives the sampler of \cref{sec:sampler} for a lattice of $n_x\times n_y$ windows, \ie, $(n_x+1)\times(n_y+1)$ cells; every token inherits the level of its cell. Cells at level $0$ enter later windows as clean context and are not updated. Within an anti-diagonal, the averaged estimate $\xhat$ of each step is the self-conditioning input $\mathbf h$ of the next step (\cref{sec:sampler}); at the start of each anti-diagonal, $\mathbf h$ is zero, as in the first pass during training.

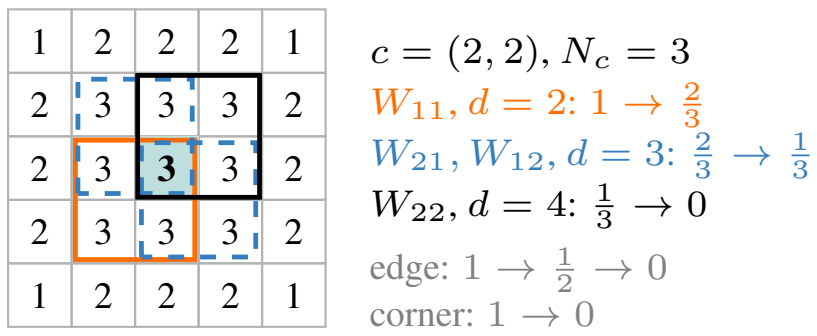
\begin{figure}[t]
\centering
\begin{tikzpicture}[x=0.42cm,y=0.42cm]
  \foreach \a/\b/\n in {0/0/1,1/0/2,2/0/2,3/0/2,4/0/1, 0/1/2,1/1/3,2/1/3,3/1/3,4/1/2, 0/2/2,1/2/3,2/2/3,3/2/3,4/2/2,
                        0/3/2,1/3/3,2/3/3,3/3/3,4/3/2, 0/4/1,1/4/2,2/4/2,3/4/2,4/4/1}{
    \draw[gray!60] (\a,\b) rectangle ++(1,1);
    \node[font=\scriptsize] at (\a+0.5,\b+0.5) {\n};
  }
  \fill[teal!25] (2,2) rectangle ++(1,1); \node[font=\scriptsize\bfseries] at (2.5,2.5) {3};
  \draw[orange!85!red, line width=0.9pt] (1.06,1.06) rectangle (2.94,2.94);
  \draw[cvprblue, line width=0.9pt, dashed] (2.1,1.1) rectangle (3.9,2.9);
  \draw[cvprblue, line width=0.9pt, dashed] (1.1,2.1) rectangle (2.9,3.9);
  \draw[black, line width=0.9pt] (2.04,2.04) rectangle (3.96,3.96);
  \node[font=\scriptsize, anchor=west] at (5.4,4.3) {$c=(2,2)$, $N_c=3$};
  \node[font=\scriptsize, anchor=west, text=orange!85!red] at (5.4,3.5) {$\win_{11}$, $d=2$: $1\to\frac23$};
  \node[font=\scriptsize, anchor=west, text=cvprblue] at (5.4,2.7) {$\win_{21},\win_{12}$, $d=3$: $\frac23\to\frac13$};
  \node[font=\scriptsize, anchor=west] at (5.4,1.9) {$\win_{22}$, $d=4$: $\frac13\to0$};
  \node[font=\scriptsize, anchor=west, text=gray] at (5.4,0.9) {edge: $1\to\frac12\to0$};
  \node[font=\scriptsize, anchor=west, text=gray] at (5.4,0.2) {corner: $1\to0$};
\end{tikzpicture}
\vspace{-0.6em}
\caption{\textbf{Cell Revisability.} Number of anti-diagonals whose windows cover each cell, for $4\times4$ windows. The highlighted interior cell $(2,2)$ is covered by three anti-diagonals, and its level decreases $1\to\frac23\to\frac13\to0$; edge cells are covered twice and corner cells once.}
\label{fig:supp_nc}
\vspace{-0.8em}
\end{figure}

\paragraph{Revision span of a cell}
The level of a cell is non-increasing and changes only during the anti-diagonals whose windows cover it. After the $n$-th of them it is at $1-n/N_c$, which is zero only during the last one. Since $N_c$ is computed from the whole requested lattice, a cell on the current frontier keeps a positive level until its last covering window has been processed: interior cells stay revisable over three anti-diagonals, edge cells over two, and corner cells ($N_c=1$) are completed by their only window. \Cref{fig:supp_nc} shows an example.

\begin{algorithm}[t]
\caption{Wavefront sampler}
\label{alg:supp_wavefront}
\small
\DontPrintSemicolon
\KwIn{denoiser $\den$, lattice $n_x\times n_y$, steps $K_0$, $K$, $\eta$}
\KwOut{3D Gaussians of the scene}
\ForEach{cell $c$}{
  $N_c\leftarrow|\{i+j:\win_{ij}\ni c\}|$; $n_c\leftarrow0$; $\lv_c\leftarrow1$\;
  draw $\mathbf x_c\sim\mathcal N(\mathbf 0,\mathbf I)$\;
}
\For{$d=0$ \KwTo $n_x+n_y-2$}{
  $\grp_d\leftarrow\{\win_{ij}:i+j=d\}$; $K_d\leftarrow K_0$ if $d=0$, else $K$\;
  \ForEach{cell $c$ covered by $\grp_d$}{
    $n_c\leftarrow n_c+1$; $\lv^{\mathrm{start}}_c\leftarrow\lv_c$; $\lv^{\mathrm{stop}}_c\leftarrow1-n_c/N_c$ (\cref{eq:coverage})\;
  }
  $\mathbf h\leftarrow\mathbf 0$\;
  \For{$k=1$ \KwTo $K_d$}{
    $\tau\leftarrow(k-1)/K_d$, $\tau'\leftarrow k/K_d$; levels $\lv_\tok(\tau)$, $\lv_\tok(\tau')$ by \cref{eq:coupled}\;
    \ForEach(\tcp*[f]{batched}){$\win\in\grp_d$}{
      $(\hat{\mathbf x}^{0,\win},\hat{\boldsymbol\epsilon}^{\win})\leftarrow\den(\mathbf x_\win,\lvmap_\win(\tau),\boldsymbol\phi_\win,\mathbf h_\win)$, clip $\hat{\mathbf x}^{0,\win}$\;
    }
    average $\hat{\mathbf x}^{0,\win}$ and $\hat{\boldsymbol\epsilon}^{\win}$ over the windows of $\grp_d$ that share a token (\cref{eq:avg})\;
    \ForEach{token $\tok$ of a cell covered by $\grp_d$ with $\lv_\tok(\tau)>\lv_\tok(\tau')$}{
      $\mathbf x_\tok\leftarrow\mathrm{DDIM}_\eta(\mathbf x_\tok,\xhat_\tok,\ephat_\tok;\lv_\tok(\tau)\to\lv_\tok(\tau'))$\;
    }
    $\mathbf h\leftarrow\xhat$ (self-conditioning input)\;
  }
  \ForEach{cell $c$ covered by $\grp_d$}{
    $\lv_c\leftarrow\lv^{\mathrm{stop}}_c$\;
    \lIf{$\lv_c=0$}{snap the occupancy of $c$ to $\pm1$ and zero the latents of empty voxels}
  }
}
decode every $4$\,m tile with the TRELLIS decoder\;
\end{algorithm}

\subsection{Ablation Models}
\label{sec:supp_variants}
The $95$\,M and the VQ-token model (\cref{sec:supp_repr}) share the trunk of 12 blocks of width $768$; the VQ model operates on $20^3$ cells of $0.2$\,m, each holding the $12$ bits of its VQ code and an occupancy channel, with blocks of $2^3$ cells forming $1{,}000$ tokens of $104$ values. The two-stage model of \cref{tab:ablation} (row~2) uses two denoisers of width $512$ (12 blocks, 8 heads, $2\times45$\,M transformer parameters) with the canvas, tokens, tile phase, mixture, schedule, and 85k steps of the joint $95$\,M model. Its first stage denoises only the occupancy and rolls out the whole world with the wavefront sampler; the second denoises the latent channels with the same plan, conditioned on that occupancy, and is trained on the ground-truth occupancy, as the second stages of TRELLIS and \wg.
\section{Uncurated Samples}
\label{sec:supp_gallery}

\begin{figure*}[p]
  \centering
  \includegraphics[width=0.92\textwidth]{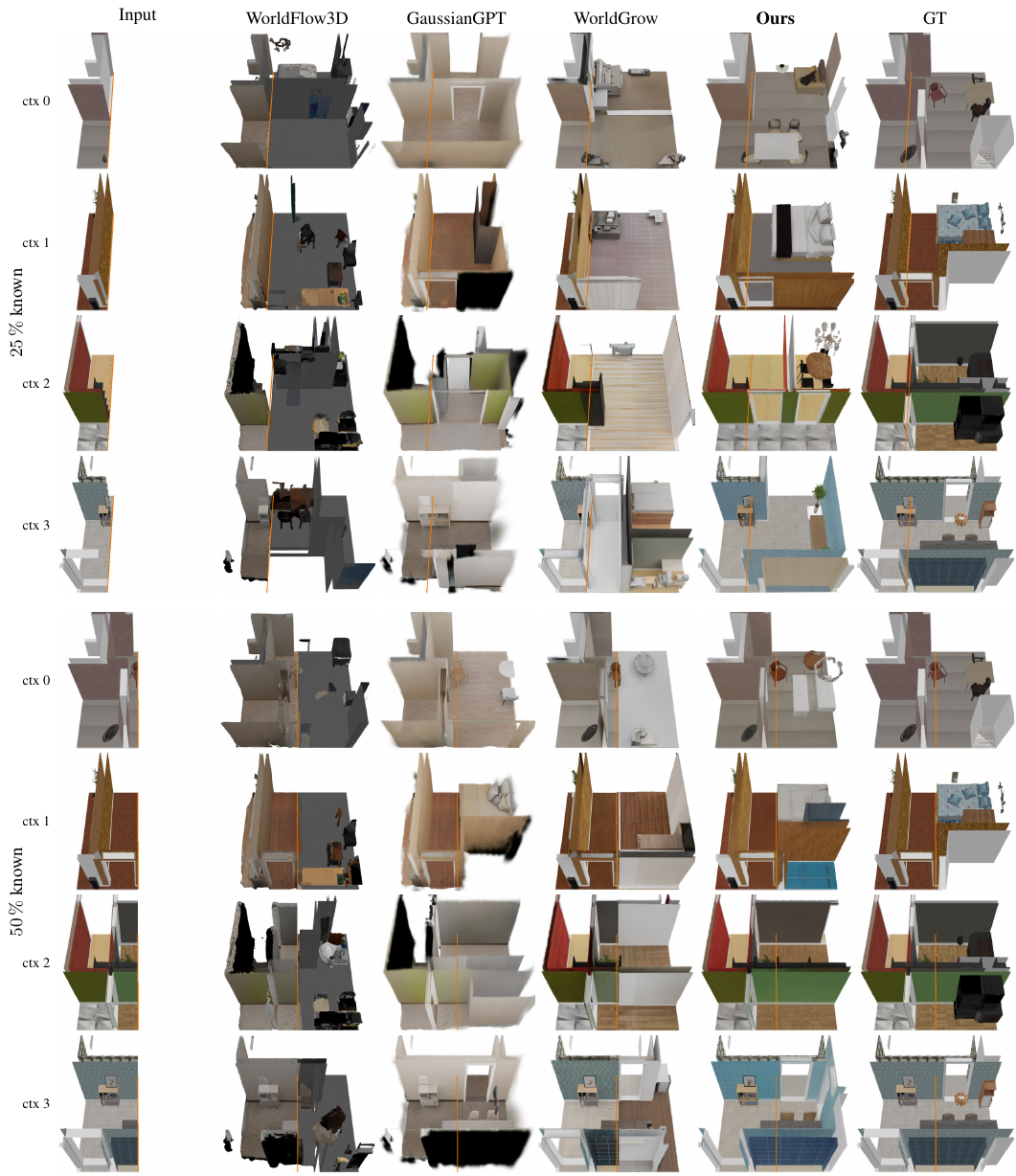}
  \vspace{-0.6em}
  \caption{\textbf{Uncurated 3D-FRONT completions.} The orange line on the floor marks the end of the given context. Everything to its right is generated. Top: $25\,\%$ known, bottom: $50\,\%$ known, for the first four contexts of the fixed context order and the first draw of every method, without selection. Same camera for all panels. Geometry above $2.4$\,m removed.}
  \label{fig:supp_gallery_completion}
\end{figure*}

\begin{figure*}[t]
  \centering
  \includegraphics[width=\textwidth]{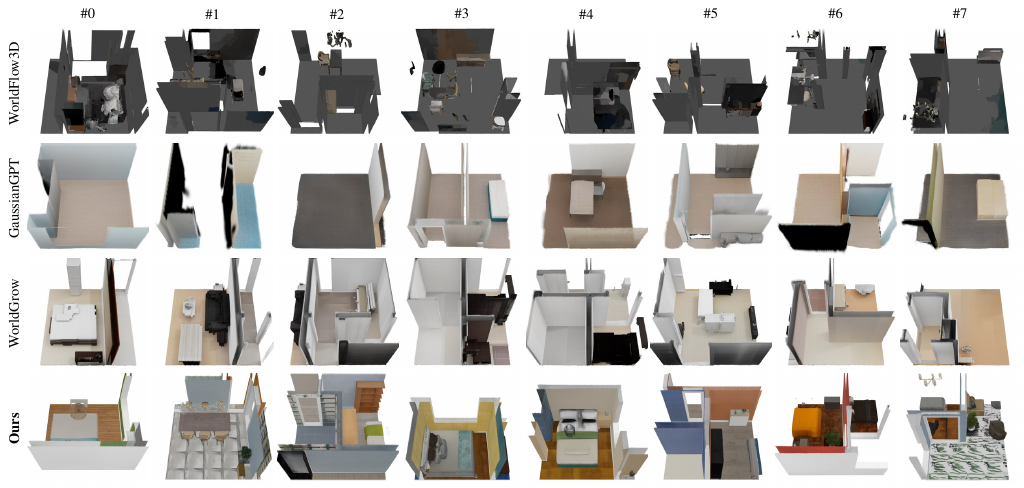}
  \vspace{-1.6em}
  \caption{\textbf{Uncurated unconditional samples.} The first eight windows of each evaluation set of \cref{tab:uncond} in their stored order, without selection (\wfd: the six crops of scene $0$ and two of scene $1$. \wg: the eight windows of world $0$ in the set. Ours: sampling seeds $0$--$7$). Same camera for all panels. Geometry above $2.4$\,m removed.}
  \label{fig:supp_gallery_uncond}
\end{figure*}

Unlike the selected examples of the main paper, \cref{fig:supp_gallery_uncond,fig:supp_gallery_completion} show samples chosen by a rule fixed in advance, the same for every method and stated in each caption. Every item is rendered from the sample scored in \cref{tab:uncond,tab:completion}, with one fixed camera for all items and methods (azimuth $270^\circ$, elevation $60^\circ$, $36^\circ$ horizontal field of view, aimed at $(2,2,0.5)$\,m of the window from $8.6$\,m), and everything above $2.4$\,m removed. Each method is shown in its own representation (Gaussians; the vertex-colored mesh for \wfd; the original mesh for input and GT).

\begin{figure*}[p]
  \centering
  \includegraphics[width=0.9\textwidth]{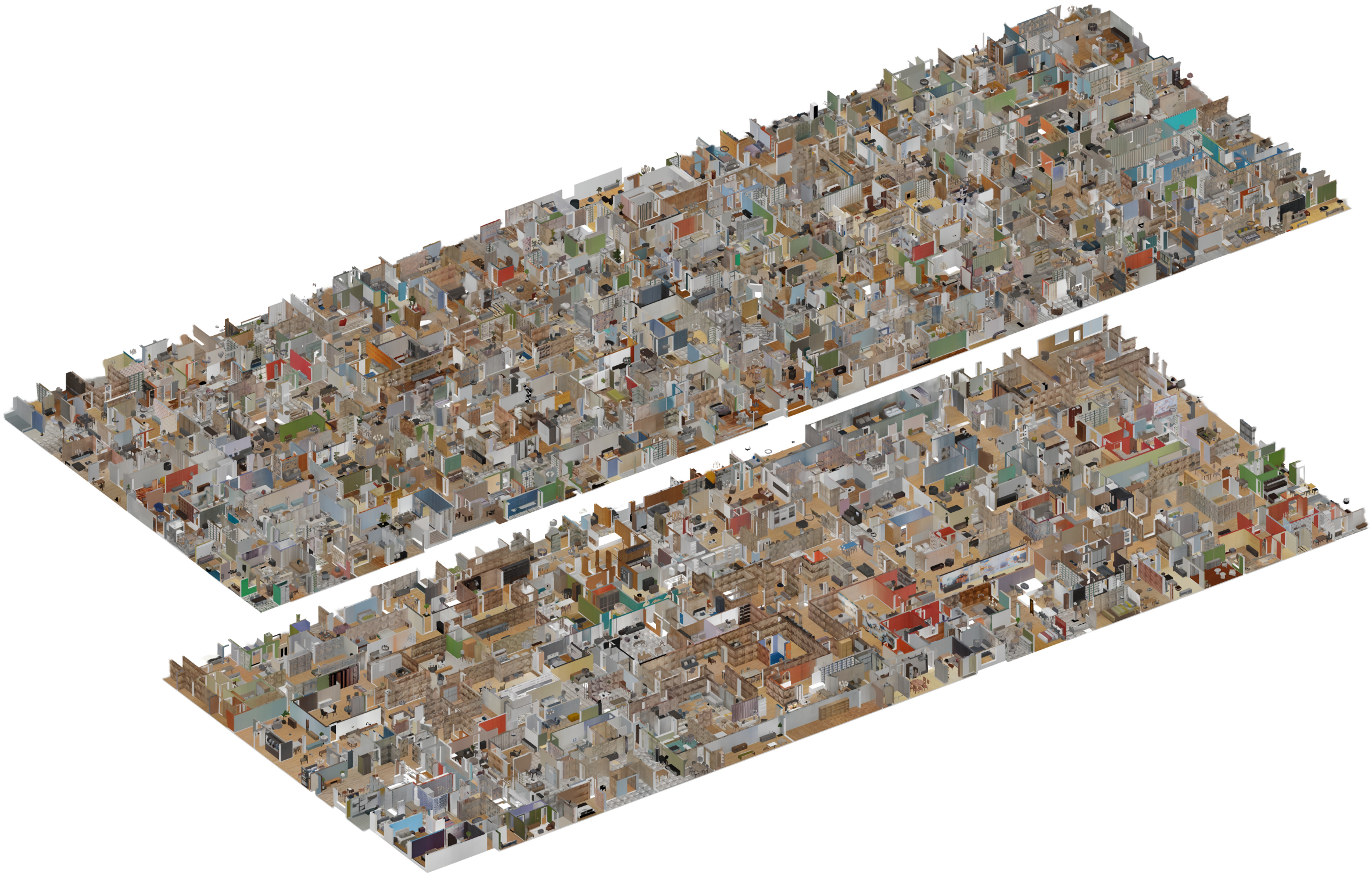}
  \vspace{-0.8em}
  \caption{\textbf{Two large scenes generated by our final model} with the wavefront sampler. Top: $146\times50$\,m ($72\times24$ windows, seed 2026); bottom: $126\times50$\,m ($62\times24$ windows, seed 7311). Orthographic view, both at the same scale. Walls cut at $2.4$\,m.}
  \label{fig:supp_full_oblique}
\end{figure*}

\section{Additional Rollouts}
\label{sec:rollouts}
\label{sec:supp_full_rollouts}

\Cref{fig:supp_full_oblique} shows complete rollouts of our final model (318\,M, 120k steps) with the wavefront sampler ($K_0=1{,}000$, $K=128$, $\eta=1$) on lattices of $72\times24$ and $62\times24$ windows.

\end{document}